\documentclass[10pt,twocolumn,letterpaper]{article}

\usepackage[pagenumbers]{cvpr} 

\usepackage{cuted} 

\usepackage{currfile} 

\usepackage{caption} 

\usepackage{float}
\usepackage{multirow}
\definecolor{cvprblue}{rgb}{0.21,0.49,0.74}
\usepackage[breaklinks,colorlinks,allcolors=cvprblue]{hyperref}

\title{Degradation-Aware HRSI-Guided DSM Super-Resolution with Bidirectional Cross-Scale Interaction and Anisotropic Diffusion}

\author{Zhihua Hu$^{1}$ \quad Shihao Zhao$^{1}$ \quad Kao Zhang$^{1}$ \quad Ming Li$^{1}$ \quad Quan Wu$^{1}$\\
Xin Ding$^{1}$ \quad Zhenglong Ding$^{1}$ \quad Feng Jiang$^{1}$ \quad Yuxuan Liu$^{2}$\\[4pt]
\small $^{1}$Nanjing University of Information Science and Technology\\
\small $^{2}$Chinese Academy of Surveying and Mapping}

\begin{document}
\maketitle

\begin{abstract}
    \indent Digital surface models (DSMs) are widely used for urban 3D reconstruction, but low-resolution DSMs (LRDSMs) often lack fine geometric details. High-resolution remote sensing imagery (HRSI) can help recover these details. However, spatially varying blur, elevation errors, and geometric information loss make HRSI–DSM fusion, cross-scale interaction, and boundary preservation difficult. To address these problems, we propose DA-GDAD, a degradation-aware HRSI-guided DSM super-resolution framework. Specifically, the Multi-Scale Geometry-Aware Degradation Estimator (MGDE) predicts scale-specific degradation maps to guide adaptive HRSI feature injection. Bidirectional Degradation-Aware Cross-Scale Interaction (BDCSI) uses adjacent-scale feature differences and degradation estimates to exchange complementary information across scales. Finally, HRSI-Calibrated Anisotropic Diffusion (HCAD) combines learned HRSI–DSM structural guidance with calibrated HRSI feature gradients to suppress local surface fluctuations while preserving elevation boundaries. Experiments on SWISS, Potsdam, and Vaihingen show RMSE reductions of 10.1\%–32.0\%, 5.6\%–35.4\%, and 10.4\%–36.8\%, respectively, compared with other learning-based methods. DA-GDAD also reduces building-boundary position error by 11.0\% and improves elevation-profile SSIM by 10.6\%. It consistently achieves the lowest RMSE under different degradation conditions.
\end{abstract}
    
\section{Introduction}

\begin{figure}[t]
    \centering
    \includegraphics[width=\linewidth]{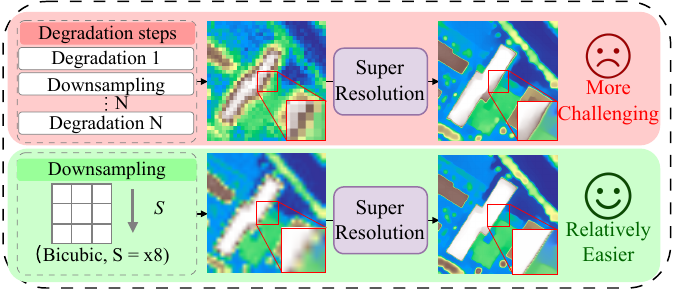}
    \caption{Illustration of DSM super-resolution under different degradation processes. Compared with conventional bicubic downsampling, spatially varying degradation introduces more complex distortions into LRDSM observations, making the recovery of building boundaries and fine-scale geometry more challenging.}
    \label{fig:boundarya}
\end{figure}
\begin{figure}[t]
    \centering
    \includegraphics[width=\linewidth]{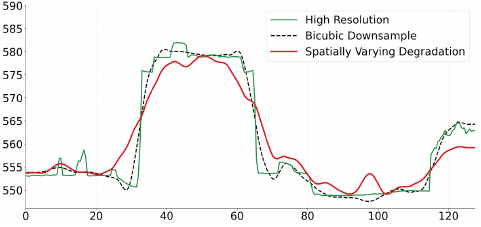}
    \caption{Comparison of elevation profiles obtained from bicubic downsampling and spatially varying degradation. The latter produces more pronounced elevation deviations and distorted height transitions relative to the reference HRDSM.}
    \label{fig:boundaryb}
\end{figure}

Digital surface models (DSMs) represent surface elevations on regular grids~\cite{app1} and support urban height estimation and 3D reconstruction~\cite{app2,app3,app4,ref-5}. However, limited acquisition resolution, image-matching errors, and occlusions can introduce geometric errors~\cite{ref-14}. To recover missing structures, recent methods use high-resolution remote sensing imagery (HRSI) to guide DSM super-resolution~\cite{res1,methods,ref-14}. Compared with interpolation~\cite{bicubic} and single-modal elevation reconstruction~\cite{ref-RRDPM}, HRSI guidance provides spatial cues~\cite{geometric1,geometric2}, particularly around building boundaries and other elevation discontinuities~\cite{complement1,complement2}.

Many existing DEM/DSM super-resolution studies synthesize low-resolution elevation observations through conventional downsampling~\cite{ref-EDEM,ref-InternalExternal,ref-DDMAFN}. However, this process does not fully capture the spatially varying blur, noise, and elevation errors that make DSM reconstruction difficult~\cite{ref-14,ref-nowlrdsm2,degradation}. As illustrated in Fig.~\ref{fig:boundarya}, spatially varying degradation introduces more complex distortions than conventional bicubic downsampling, making DSM super-resolution more challenging, particularly around building boundaries and fine-scale structures. The elevation profiles in Fig.~\ref{fig:boundaryb} further reveal pronounced height deviations and distorted elevation transitions caused by such degradation. This suggests that HRSI guidance should adapt to local degradation at different scales. Another challenge is how to combine information from different feature scales. Fine-scale features capture local geometric details, while coarse-scale features provide broader spatial context~\cite{HRSI1,HRSI2,HRSI3}. Although bidirectional feature pyramids allow information exchange across scales~\cite{ref-EfficientDet}, existing fusion methods often overlook differences between adjacent-scale features and their associated degradation. Preserving building boundaries is also difficult. Interpolation can blur sharp elevation changes~\cite{ref-JSPSR,bicubic}, while anisotropic diffusion may either oversmooth boundaries or fail to remove local surface fluctuations. DADA alternates guided anisotropic diffusion with a low-resolution (LR) consistency adjustment that forces the reconstructed depth map to reproduce the LR observation after downsampling~\cite{DADA}. However, this constraint assumes a fixed downsampling model and may be less suitable for DSMs affected by spatially varying blur, noise, and elevation errors. These limitations motivate degradation-aware cross-scale interaction and geometric boundary-preserving refinement.

To address these challenges, we propose DA-GDAD, a degradation-aware HRSI-guided DSM super-resolution framework designed to improve elevation reconstruction and geometric structure preservation. To account for spatially varying degradation, the Multi-Scale Geometry-Aware Degradation Estimator (MGDE) learns scale-specific degradation maps under explicit reconstruction-error supervision, which guide adaptive HRSI--DSM feature fusion. Building on these degradation-aware features, Bidirectional Degradation-Aware Cross-Scale Interaction (BDCSI) uses adjacent-scale feature differences and degradation estimates to regulate information exchange in both top-down and bottom-up directions. The enhanced features are then integrated to reconstruct an initial DSM. To further preserve geometric details during refinement, we introduce HRSI-Calibrated Anisotropic Diffusion (HCAD), which extends DADA~\cite{DADA} by combining learned HRSI--DSM structural guidance with calibrated local HRSI gradients to smooth surface fluctuations while preserving elevation discontinuities.

Our contributions are summarized as follows:
\begin{enumerate}
    \item We propose MGDE, which integrates DSM geometric descriptors, multi-receptive-field enhancement, and cross-scale degradation aggregation to learn spatially varying degradation-aware representations. Reconstruction-error-derived supervision enables adaptive HRSI feature injection at multiple scales.

    \item We develop BDCSI, incorporating adjacent-scale feature discrepancies and the predicted degradation maps into bidirectional gated interactions to selectively propagate complementary geometric information across resolutions.

    \item We introduce HCAD, an adaptive anisotropic diffusion refinement mechanism combining learned HRSI--DSM structural guidance with calibrated HRSI feature gradients to regulate conduction coefficients, preserving sharp elevation discontinuities while improving surface continuity in flat regions.
\end{enumerate}
\section{Related Work}

\noindent\textbf{Single-Modal DEM Super-Resolution.} Single-modal methods recover fine-scale elevations from low-resolution height observations without external imagery. Terrain-aware constraints~\cite{ref-TfaSR} and topographic representations improve landform reconstruction~\cite{ref-TTSR}, while contextual modeling and continuous elevation representations capture broader spatial dependencies~\cite{ref-ContextDEM,ref-CDEM}. To address terrain heterogeneity and detail loss, Han et al.~\cite{ref-ELSR} explored geographical zoning, Wen et al.~\cite{ref-DuffNet} separated frequency features, and Chen et al.~\cite{ref-RRDPM} used residual diffusion. These studies primarily address terrain-focused DEMs, whereas urban DSMs additionally contain buildings with distinct roof structures and abrupt height discontinuities~\cite{ref-UrbanDSM}. Recovering such geometry from heavily degraded elevation observations remains challenging.

\noindent\textbf{HRSI-Guided DEM/DSM Super-Resolution.} HRSI provides complementary structural cues. Existing studies have explored texture transfer~\cite{res1} and adversarial fusion~\cite{methods} to exploit image information, while frequency-selective interaction~\cite{HRSI1} and topography-aware Transformers~\cite{ref-ATTSR} improve cross-modal learning. Semantic multitask guidance~\cite{complement1} and spatial propagation~\cite{ref-JSPSR} offer additional strategies for DEM reconstruction. For DSMs, image-conditioned stereo reconstruction refinement~\cite{ref-ResDepth} and residual-diffusion super-resolution under real-world degradation~\cite{ref-14} have been investigated. Degradation-adaptive restoration has also been studied in remote sensing image super-resolution~\cite{ref-UDASR}. However, jointly using scale-specific DSM degradation estimates to control HRSI fusion and bidirectional cross-scale interaction, while suppressing texture-induced geometric errors, remains insufficiently explored.

\section{Methodology}
\begin{figure*}[t]
    \centering
    \includegraphics[width=\textwidth,height=0.66\textwidth]{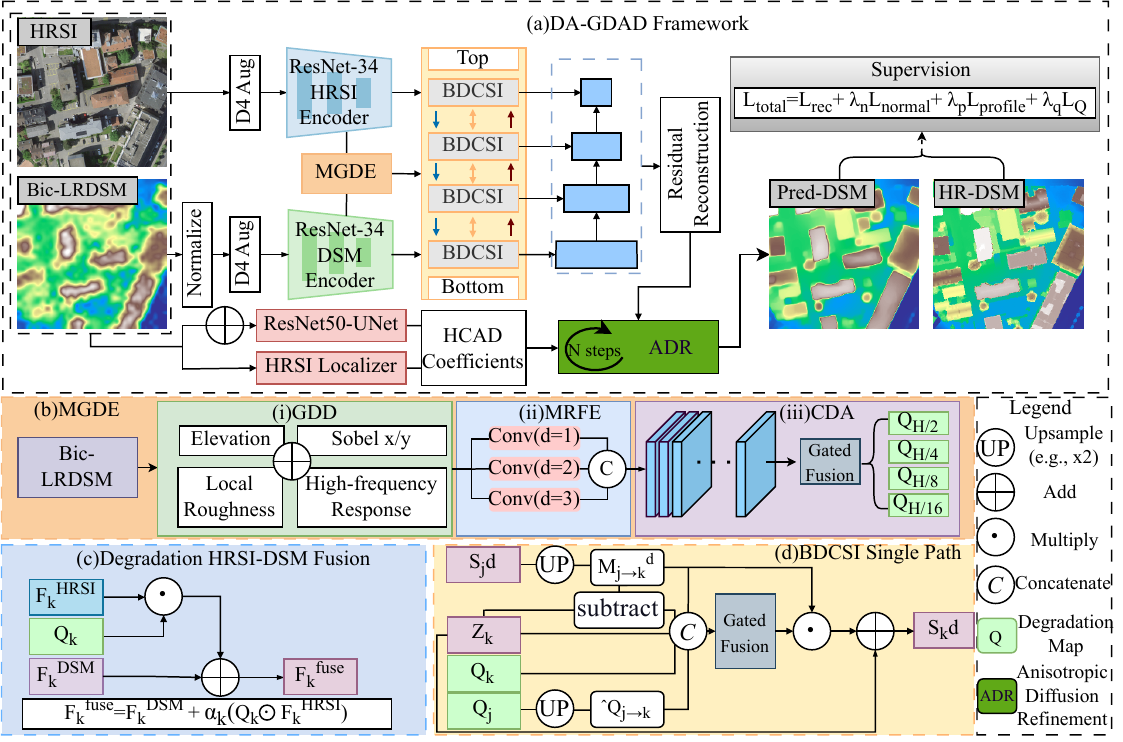}
    \caption{Overall architecture of DA-GDAD. (a) Dual-stream ResNet-34 feature extraction, MGDE-guided HRSI--DSM fusion, bidirectional cross-scale interaction (BDCSI), progressive residual reconstruction, and anisotropic diffusion refinement (HCAD). (b) MGDE consists of three components: (i) geometric degradation descriptor (GDD), (ii) multi-receptive-field enhancement (MRFE), and (iii) cross-scale degradation aggregation (CDA). (c) Degradation-aware HRSI--DSM feature fusion. (d) A single BDCSI interaction path incorporating cross-scale feature discrepancies and degradation-aware gated fusion. HRDSM is used only for training supervision.}
    \label{fig:framework}
\end{figure*}

\noindent\textbf{Framework Overview.} As shown in Fig.~\ref{fig:framework}, DA-GDAD comprises (i) a Multi-Scale Geometry-Aware Degradation Estimator (MGDE) that uses reconstruction-error supervision for HRSI--DSM fusion; (ii) Bidirectional Degradation-Aware Cross-Scale Interaction (BDCSI) that exchanges features using discrepancies and predicted degradation maps; and (iii) HRSI-Calibrated Anisotropic Diffusion (HCAD) that refines elevations while preserving elevation discontinuities.

\noindent\textbf{Dual-Stream Backbone.} In contrast to four-channel early fusion~\cite{ref-14,methods}, we use independent ResNet-34~\cite{ref-ResNet} encoders for HRSI $\mathbf{I}\in\mathbb{R}^{H\times W\times C}$ ($C=3$) and normalized bicubic-upsampled LRDSM $\tilde{\mathbf{D}}_l\in\mathbb{R}^{H\times W}$ to preserve modality-specific features~\cite{complement2,complement1}. Given the LRDSM $\mathbf{D}$, we obtain $\mathbf{D}_{\mathrm{bic}}=\mathrm{Bicubic}(\mathbf{D})$ and normalize it as $\tilde{\mathbf{D}}_l=(\mathbf{D}_{\mathrm{bic}}-\mu_{\mathrm{bic}})/s_D$, where $\mu_{\mathrm{bic}}$ is its spatial mean and $s_D$ is a fixed normalization scale. The DSM encoder's first convolution is initialized by averaging the HRSI filters across channels. Both encoders extract features at $\frac{H}{2}$, $\frac{H}{4}$, $\frac{H}{8}$, and $\frac{H}{16}$; the deepest features undergo modality-specific projections while retaining 256 channels.

\subsection{Multi-Scale Geometry-Aware Degradation Estimator}

MGDE comprises three components: Geometric Degradation Descriptor (GDD), Multi-Receptive-Field Enhancement (MRFE), and Cross-Scale Degradation Aggregation (CDA).

\noindent\textbf{Geometric Degradation Descriptor (GDD).} To characterize spatially varying LRDSM degradation, GDD combines three measurements from normalized bicubic-upsampled LRDSM $\tilde{\mathbf{D}}_l$ : (i) Sobel gradients to capture horizontal and vertical elevation variations; (ii) local roughness~\cite{ref-GrohmannRoughness} to quantify elevation fluctuations within a neighborhood; and (iii) high-frequency responses to characterize local geometric details. These measurements are formulated as follows:

\begin{equation}
R(i,j)=\sqrt{\frac{1}{|\Omega_{ij}|}\sum_{(u,v)\in\Omega_{ij}}\left(\tilde{D}_l(u,v)-\mu_{ij}\right)^2+\epsilon},
\label{eq:gdd_roughness}
\end{equation}

\begin{equation}
T(i,j)=\left|\tilde{D}_l(i,j)-\mu_{ij}\right|,
\label{eq:gdd_highfreq}
\end{equation}

\begin{equation}
\mathbf{F}_{\mathrm{GDD}}=\operatorname{Conv}_{3\times3}\left([\tilde{\mathbf{D}}_l,G_x,G_y,R,T]\right).
\label{eq:gdd_feature}
\end{equation}

where $\Omega_{ij}$ is the $5\times5$ neighborhood, $\mu_{ij}$ is its mean elevation, and $\epsilon$ ensures numerical stability. $G_x$ and $G_y$ are Sobel gradients; $R$ and $T$ represent roughness and absolute deviation from $\mu_{ij}$, respectively. A $3\times3$ convolution projects the five-channel descriptor to 32-channel features $\mathbf{F}_{\mathrm{GDD}}$.

\noindent\textbf{Multi-Receptive-Field Enhancement (MRFE).} To capture structures over different spatial ranges, MRFE constructs features at four scales through stride-2 convolutional downsampling. At each scale, three parallel $3\times3$ dilated convolutions~\cite{ref-DilatedConv} with dilation rates of $1$, $2$, and $3$ extract geometric information over different receptive fields. Their responses are concatenated and integrated through residual fusion:

\begin{equation}
\begin{aligned}
\mathbf{X}_k &= \operatorname{Down}_k(\mathbf{P}_{\frac{k}{2}}),\\
\mathbf{P}_k &= \mathbf{X}_k+\gamma_k\Psi_k\left([\phi_d(\mathbf{X}_k)]_{d=1}^{3}\right).
\end{aligned}
\label{eq:mrfe}
\end{equation}

where $k\in\{2,4,8,16\}$, $\mathbf{P}_1=\mathbf{F}_{\mathrm{GDD}}$ denotes the initial geometric features, $\operatorname{Down}_k$ represents stride-2 convolutional downsampling, $\phi_d$ denotes dilated convolution with rate $d$, $\Psi_k$ fuses the concatenated features, and $\gamma_k$ is a learnable residual scaling factor.

MRFE extracts scale-specific features but does not explicitly propagate coarse-scale context to finer scales.

\noindent\textbf{Cross-Scale Degradation Aggregation (CDA).} CDA adds gated top-down aggregation~\cite{ref-FPN} by upsampling enhanced coarse features $\mathbf{E}_{2k}$ and aligning them with finer features $\mathbf{P}_k$:

\begin{equation}
\begin{aligned}
\mathbf{U}_k &= \operatorname{Conv}_{1\times1}(\operatorname{Up}(\mathbf{E}_{2k})),\\
\mathbf{A}_k &= \sigma\left(\operatorname{Conv}_{3\times3}([\mathbf{P}_k,\mathbf{U}_k])\right),\\
\mathbf{E}_k &= \mathbf{P}_k+\mathbf{A}_k\odot\mathbf{U}_k,\\
\mathbf{Q}_k &= \sigma\left(\operatorname{Conv}_{1\times1}(\mathbf{E}_k)\right).
\end{aligned}
\label{eq:cda}
\end{equation}

where $\operatorname{Up}$ denotes bilinear upsampling, $\mathbf{A}_k$ represents the adaptive gate controlling coarse-scale information injection, and $\mathbf{E}_k$ denotes the aggregated geometric features. Starting from $\mathbf{E}_{16}=\mathbf{P}_{16}$, CDA progressively aggregates features at scales $k\in\{8,4,2\}$. Independent prediction heads then generate four scale-specific degradation-aware maps $\{\mathbf{Q}_2,\mathbf{Q}_4,\mathbf{Q}_8,\mathbf{Q}_{16}\}$, which encode spatial variations in reconstruction difficulty and guide subsequent HRSI–DSM feature fusion and BDCSI.

\noindent\textbf{Degradation-Aware Feature Fusion.} The multi-scale degradation maps predicted by MGDE regulate HRSI feature injection adaptively to account for spatially varying degradation. The fusion is formulated as

\begin{equation}
\mathbf{F}_k^{\mathrm{fuse}}=\mathbf{F}_k^{\mathrm{DSM}}+\alpha_k\left(\mathbf{Q}_k\odot\mathbf{F}_k^{\mathrm{HRSI}}\right),
\label{eq:mgde_fusion}
\end{equation}

where $\mathbf{F}_k^{\mathrm{DSM}}$ and $\mathbf{F}_k^{\mathrm{HRSI}}$ denote DSM and HRSI features at scale $k$, respectively. $\mathbf{Q}_k$ represents the predicted degradation map, $\alpha_k$ is a learnable scale-specific coefficient, and $\odot$ denotes element-wise multiplication. The resulting degradation-aware features are then passed to BDCSI for bidirectional cross-scale interaction.

\subsection{Bidirectional Degradation-Aware Cross-Scale Interaction}
\label{sec:bdcsi}

To overcome the limitations of MGDE in cross-scale feature exchange and existing bidirectional pyramids~\cite{ref-EfficientDet} in modeling spatially varying DSM degradation, BDCSI introduces degradation-aware gated bidirectional interaction.

Specifically, fused features are projected into a shared space via $1\times1$ convolutions to obtain $\mathbf{Z}_k$. For each adjacent scale pair $(j,k)$, the source feature is aligned to the target resolution. A degradation-discrepancy gate combines both features, their absolute difference, and degradation maps from both scales. The interaction is formulated as

\begin{equation}
\begin{aligned}
\mathbf{M}_{j\rightarrow k}^{d}
&=\mathcal{R}_{j\rightarrow k}^{d}(\mathbf{S}_j^{d}),\\
\mathbf{G}_{j\rightarrow k}^{d}
&=\sigma\Big(\mathcal{G}_{d}\big(
[\mathbf{Z}_k,\mathbf{M}_{j\rightarrow k}^{d},
|\mathbf{Z}_k-\mathbf{M}_{j\rightarrow k}^{d}|,
\mathbf{Q}_k,\widehat{\mathbf{Q}}_{j\rightarrow k}]
\big)\Big),\\
\mathbf{S}_k^{d}
&=\mathbf{Z}_k+
\mathbf{G}_{j\rightarrow k}^{d}
\odot\mathbf{M}_{j\rightarrow k}^{d},
\end{aligned}
\label{eq:bdcsi_interaction}
\end{equation}

where $d\in\{\mathrm{td},\mathrm{bu}\}$ denotes the top-down or bottom-up direction, $\mathcal{R}_{j\rightarrow k}^{d}$ is the scale-alignment operation, and $\mathcal{G}_{d}$ denotes the directional gating network. $\widehat{\mathbf{Q}}_{j\rightarrow k}$ is the source degradation map resized to the target resolution. Information propagates sequentially along adjacent scales in both directions, and each updated source state carries information accumulated from preceding scales.

After bidirectional propagation, the directional residuals are aggregated with the original projected features:

\begin{equation}
\begin{aligned}
\mathbf{R}_k^{d}
&=\mathbf{S}_k^{d}-\mathbf{Z}_k,\\
\mathbf{F}_k^{\mathrm{out}}
&=\mathbf{F}_k^{\mathrm{fuse}}+
\eta_k\mathcal{A}_k
\left(
[\mathbf{Z}_k,\mathbf{R}_k^{\mathrm{td}},
\mathbf{R}_k^{\mathrm{bu}}]
\right),
\end{aligned}
\label{eq:bdcsi_output}
\end{equation}

where $\mathcal{A}_k$ denotes feature aggregation and $\eta_k$ is a learnable residual scaling factor. The enhanced multi-scale features are subsequently passed to the progressive decoder for DSM reconstruction.

\subsection{Progressive Residual Decoder}
To obtain an initial DSM reconstruction, the decoder integrates BDCSI-enhanced multi-scale features. Starting from the coarsest feature at resolution $\frac{H}{16}\times\frac{W}{16}$, residual blocks refine the representation. The features are progressively upsampled to $\frac{H}{8}$, $\frac{H}{4}$, and $\frac{H}{2}$ using bilinear interpolation. At each stage, upsampled features are concatenated with corresponding enhanced features and processed through convolution and residual refinement. Finally, the features are upsampled to the original resolution and refined to predict a single-channel elevation residual $\Delta\mathbf{D}$. The initial reconstruction is:
\begin{equation}
\begin{aligned}
\hat{\mathbf{D}}^{(0)}=\mathbf{D}_{\mathrm{bic}}+\Delta\mathbf{D}.
\end{aligned}
\end{equation}
The reconstructed DSM is subsequently refined by HCAD.

\subsection{HRSI-Calibrated Anisotropic Diffusion}
\label{sec:hcad}

To refine $\hat{\mathbf{D}}^{(0)}$, we adopt DADA's differentiable anisotropic diffusion framework~\cite{DADA}.
 Although deep guidance features capture large-scale structural information, fine-scale responses at elevation discontinuities may remain insufficiently represented. To address this limitation, we introduce HRSI-Calibrated Anisotropic Diffusion (HCAD), which incorporates local HRSI structural cues to complement the deep-guided conduction coefficients and improve the preservation of elevation discontinuities.

\begin{figure}[t]
    \centering
    \includegraphics[width=\columnwidth]{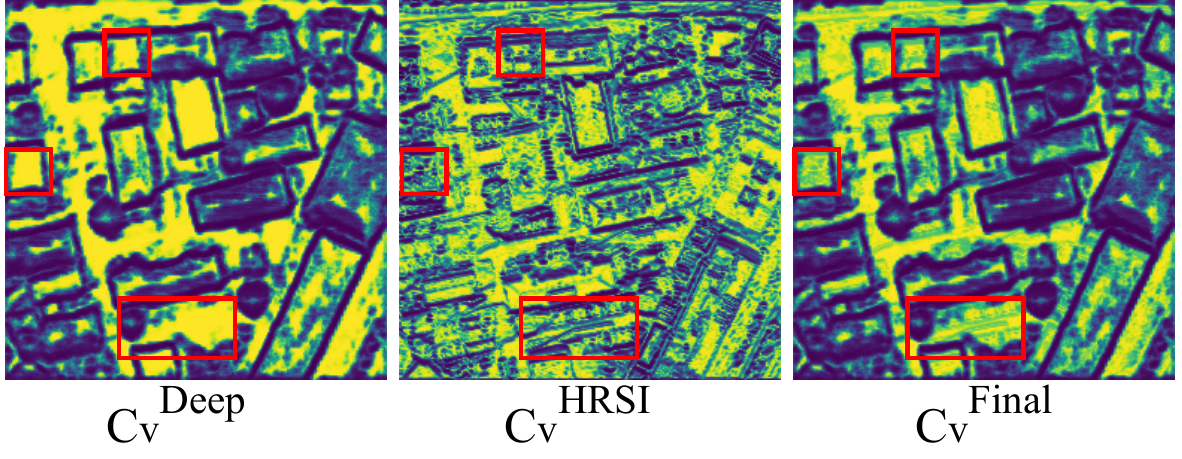}
    \caption{Visualization of vertical conduction coefficients in HCAD.}
    \label{fig:hcad_vis}
\end{figure}

A lightweight HRSI convolutional extractor provides directional feature gradients; their median calibrates the diffusion threshold:

\begin{equation}
\begin{aligned}
g_d^{I} &= \operatorname{Mean}_{c}\left(|\nabla_d\mathcal{H}(\mathbf{I})|\right),\\
K_d^{I} &= \rho\cdot\operatorname{sg}\left(\operatorname{median}(g_d^{I})\right),\\
c_d^{I} &= \frac{1}{1+(g_d^{I}/K_d^{I})^2},
\end{aligned}
\label{eq:hcad_calibration}
\end{equation}

where $\mathcal{H}$ denotes the local HRSI feature extractor, $d\in\{h,v\}$ represents the horizontal and vertical directions, $\operatorname{sg}$ denotes the stop-gradient operation, and $\rho$ is a learnable positive scaling factor. The resulting HRSI-based conduction coefficient is then used to modulate the deep-guided conduction coefficient:

\begin{equation}
c_d^{\mathrm{final}}=c_d^{\mathrm{deep}}\left[1-\beta(1-c_d^{I})\right],
\label{eq:hcad_fusion}
\end{equation}

where $\beta\in(0,1)$ is a learnable modulation factor controlling the contribution of local HRSI guidance. As shown in Fig.~\ref{fig:hcad_vis}, the deep-guided conduction coefficients primarily capture dominant structural patterns, while the HRSI-guided conduction coefficients exhibit finer spatial responses. The calibrated coefficients are subsequently applied to anisotropic diffusion initialized from $\hat{\mathbf{D}}^{(0)}$, without the low-resolution consistency adjustment used in the original DADA.

\subsection{Training Objectives}
\label{sec:training_objectives}

We jointly optimize (i) RMSE reconstruction loss $\mathcal{L}_{\mathrm{rec}}$, (ii) surface-normal consistency $\mathcal{L}_{\mathrm{normal}}$, (iii) profile-shape loss $\mathcal{L}_{\mathrm{profile}}$ comparing normalized gradients near pronounced elevation discontinuities, and (iv) multi-scale MGDE supervision $\mathcal{L}_{Q}$.

The degradation target is derived from the absolute elevation differences between bicubic-upsampled LRDSM $\mathbf{D}_{\mathrm{bic}}$ and reference HRDSM $\mathbf{D}_h$:
\begin{equation}
\mathbf{Q}^{*}=\operatorname{clip}\left(\frac{\left|\mathbf{D}_{\mathrm{bic}}-\mathbf{D}_h\right|}{T_q},0,1\right),
\end{equation}
where $T_q$ is the 95th percentile of valid reconstruction errors in the training set. We use reconstruction-error-derived targets as spatial proxies for degradation severity. The target is downsampled to four feature scales using mask-aware average pooling, and $\mathcal{L}_Q$ is computed as the equally weighted mean of masked MSE losses across scales. To preserve explicit degradation supervision, reconstruction gradients through the predicted degradation maps are detached during training.

\begin{equation}
\mathcal{L}_{\mathrm{total}}=\mathcal{L}_{\mathrm{rec}}+\lambda_n\mathcal{L}_{\mathrm{normal}}+\lambda_p\mathcal{L}_{\mathrm{profile}}+\lambda_q\mathcal{L}_{Q},
\label{eq:total_loss}
\end{equation}

where $\lambda_n$, $\lambda_p$, and $\lambda_q$ are the corresponding loss weights. Rather than estimating physical degradation parameters, the supervision encourages MGDE to learn spatial representations associated with local reconstruction difficulty. HRDSM and degradation targets are only required during training.

\section{Experiments}
\subsection{Experimental Settings}

\noindent\textbf{Datasets.} We evaluate DA-GDAD on SWISS~\cite{ref-SWISS}, ISPRS Potsdam~\cite{ref-Potsdam}, and ISPRS Vaihingen~\cite{ref-Vaihingen}. Each dataset contributes 1,000 training and 200 validation tiles; 256 $\times$ 256 patches are extracted for training. LRDSM samples are synthetically generated from reference HRDSMs using a spatially varying degradation pipeline with a downsampling factor of $\times8$. Further details on the datasets and degradation pipeline are provided in the supplementary material.

\noindent\textbf{Evaluation Metrics.} We use six metrics to evaluate DSM reconstruction: root mean squared error (RMSE), mean absolute error (MAE), normalized median absolute deviation (NMAD), relative mean absolute error (RMAE), Slope RMSE, and mean surface-normal angular error (Normal Angle). The first four metrics assess elevation reconstruction accuracy, whereas the latter two evaluate local slope consistency and surface geometry preservation. 

\subsection{Comparisons with the State of the Art}
We compare DA-GDAD with representative elevation super-resolution and DSM refinement methods, including RRDPM~\cite{ref-RRDPM}, GSRMTL~\cite{complement1}, JSPSR~\cite{ref-JSPSR}, and Real-GDSR~\cite{ref-14}. We also include ResDepth~\cite{ref-ResDepth}, which focuses on DSM refinement rather than direct LR-to-HR super-resolution.

\begin{figure}[t]
    \centering
    \includegraphics[width=\linewidth]{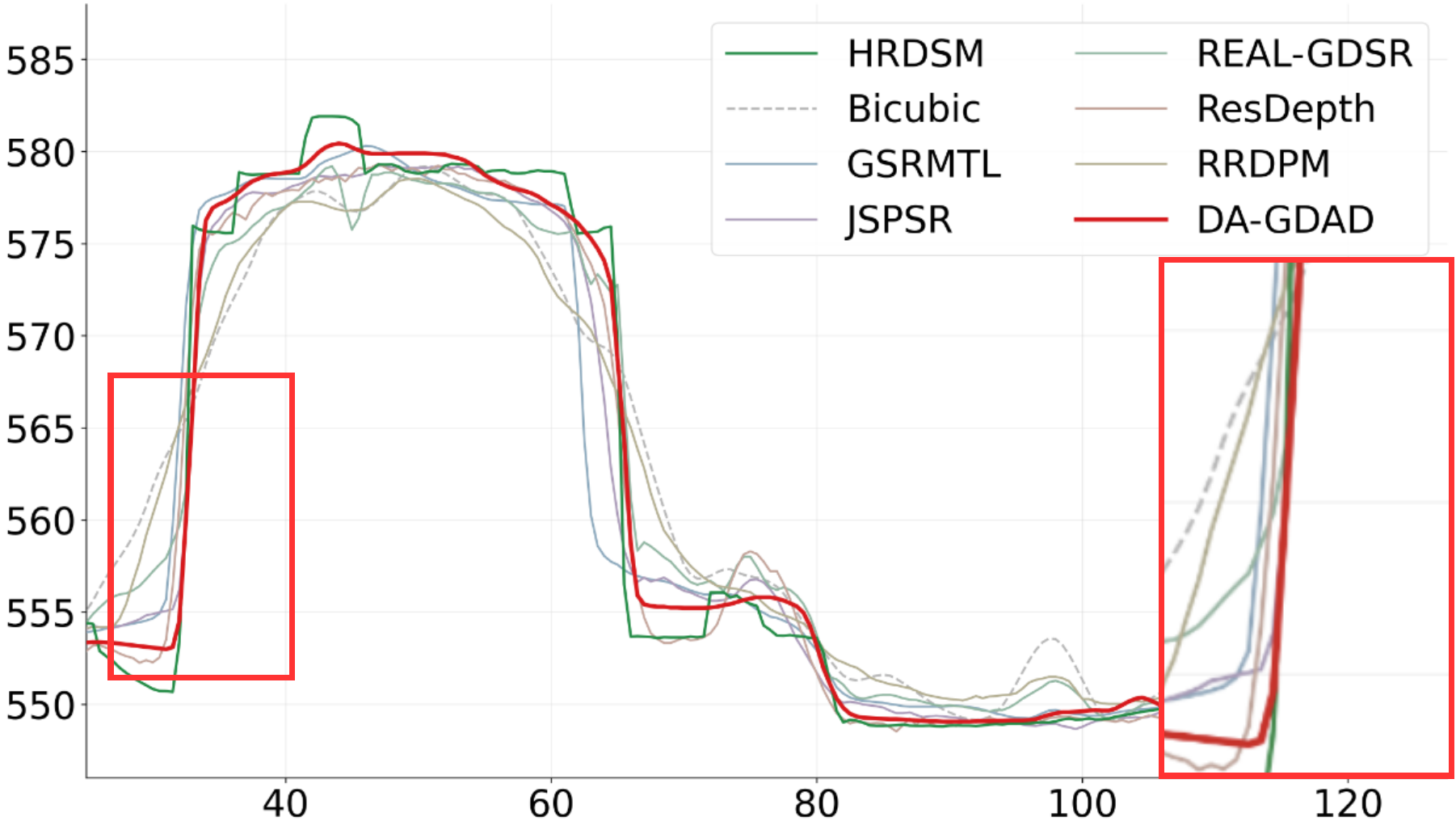}
    \caption{Comparison of elevation profiles from HRDSM and different DSM reconstruction methods along the same transect in the SWISS dataset.}
    \label{fig:boundary_profile}
\end{figure}

\begin{figure*}[t]
    \centering
    \includegraphics[width=\linewidth]{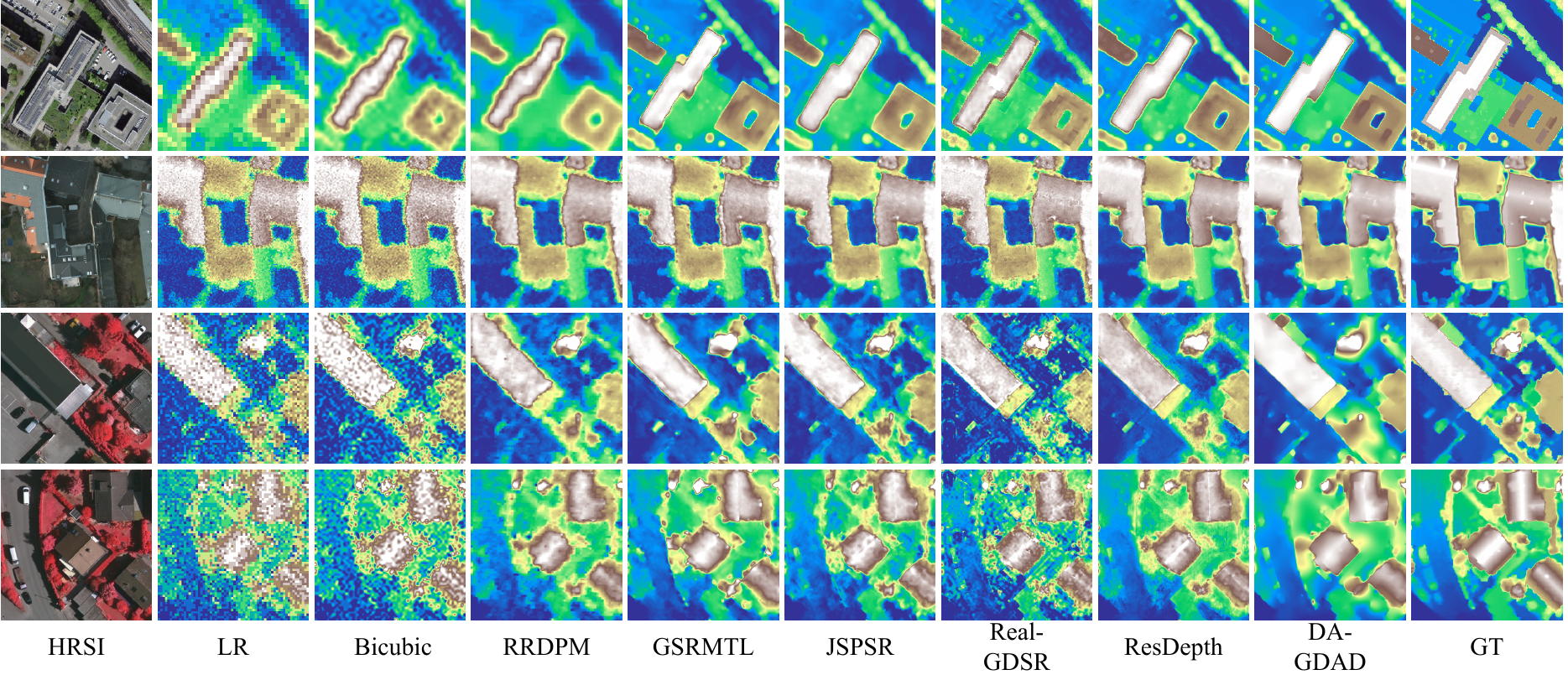}
    \caption{Qualitative comparison of DSM super-resolution methods on representative scenes with synthetically degraded LRDSM inputs. DA-GDAD better preserves building boundaries, roof structures, and elevation discontinuities while reducing reconstruction artifacts.}
    \label{fig:qualitative_comparison}
\end{figure*}

\noindent\textbf{Qualitative Analysis.} Fig.~\ref{fig:qualitative_comparison} compares the DSM reconstruction results of different methods. The differences are particularly noticeable around building boundaries and roof structures. RRDPM produces smooth but overly broad elevation transitions, making building outlines less distinct. GSRMTL recovers the main building structures but introduces distortions in their shapes, while Real-GDSR produces fragmented elevation regions and local artifacts. ResDepth preserves more fine details but also introduces high-frequency elevation variations that are absent from the reference HRDSM. In comparison, DA-GDAD produces more continuous roof surfaces and sharper building boundaries, with fewer local artifacts. 

\noindent\textbf{Quantitative Analysis.} Table~\ref{tab:independent_x8} reports the results at $\times8$ downsampling, with DA-GDAD trained and evaluated independently on each dataset. DA-GDAD achieves RMSE values of 2.04 m, 0.51 m, and 0.43 m on SWISS, Potsdam, and Vaihingen, respectively, reducing RMSE by 10.1\%, 5.6\%, and 10.4\% compared with the second-best methods. The improvements are not limited to elevation accuracy. DA-GDAD also achieves the lowest Slope RMSE and Normal Angle on all three datasets. In particular, Normal Angle decreases to 16.62°, 3.01°, and 3.26°, indicating that the reconstructed surfaces better match the reference geometry. Table~\ref{tab:combined_x8} further evaluates generalization using a model trained only on SWISS, without fine-tuning on Potsdam or Vaihingen. On the combined test set, DA-GDAD reduces RMSE from the second-best 1.11 m to 1.02 m and Normal Angle from 8.96° to 7.33°. Although Real-GDSR achieves a slightly lower RMAE, DA-GDAD performs better on the other five metrics. 

\begin{table*}[t]
    \caption{Quantitative comparison on the independent test sets of SWISS, ISPRS Potsdam, and ISPRS Vaihingen at $\times 8$ downsampling. Results are reported as mean $\pm$ standard deviation. $\downarrow$ indicates that lower is better.}
    \label{tab:independent_x8}
    \centering
    \scriptsize
    \setlength{\tabcolsep}{4pt}
    \renewcommand{\arraystretch}{1.05}
    \resizebox{\textwidth}{!}{%
    \begin{tabular}{@{}ll*{6}{c}@{}}
        \toprule
        Dataset & Method & RMSE (m) $\downarrow$ & MAE (m) $\downarrow$ & NMAD (m) $\downarrow$ & RMAE (\%) $\downarrow$ & Slope RMSE $\downarrow$ & Normal Angle ($^\circ$) $\downarrow$ \\
        \midrule
        \multirow{7}{*}{SWISS} & Bicubic & 2.97 $\pm$ 0.99 & 2.03 $\pm$ 0.75 & 1.92 $\pm$ 0.91 & 0.40 $\pm$ 0.13 & 1.19 $\pm$ 0.48 & 24.87 $\pm$ 5.60 \\
         & RRDPM & 3.00 $\pm$ 1.01 & 2.04 $\pm$ 0.80 & 1.87 $\pm$ 0.97 & 0.40 $\pm$ 0.14 & 1.22 $\pm$ 0.48 & 21.98 $\pm$ 6.48 \\
         & GSRMTL & 2.53 $\pm$ 0.93 & 1.41 $\pm$ 0.56 & 1.00 $\pm$ 0.49 & 0.27 $\pm$ 0.10 & 1.10 $\pm$ 0.42 & \underline{18.01 $\pm$ 5.17} \\
         & JSPSR & 2.64 $\pm$ 1.03 & 1.55 $\pm$ 0.66 & 1.13 $\pm$ 0.63 & 0.30 $\pm$ 0.12 & 1.15 $\pm$ 0.48 & 19.70 $\pm$ 6.15 \\
         & Real-GDSR & 2.49 $\pm$ 0.94 & 1.52 $\pm$ 0.61 & 1.21 $\pm$ 0.58 & 0.30 $\pm$ 0.11 & 1.15 $\pm$ 0.47 & 22.01 $\pm$ 5.88 \\
         & ResDepth & \underline{2.27 $\pm$ 0.86} & \underline{1.30 $\pm$ 0.54} & \underline{0.92 $\pm$ 0.49} & \underline{0.25 $\pm$ 0.10} & \underline{1.04 $\pm$ 0.44} & 18.75 $\pm$ 5.53 \\
         & DA-GDAD (Ours) & \textbf{2.04 $\pm$ 0.79} & \textbf{1.19 $\pm$ 0.51} & \textbf{0.88 $\pm$ 0.48} & \textbf{0.23 $\pm$ 0.09} & \textbf{0.97 $\pm$ 0.42} & \textbf{16.62 $\pm$ 5.55} \\
        \midrule
        \multirow{7}{*}{Potsdam} & Bicubic & 1.04 $\pm$ 0.37 & 0.68 $\pm$ 0.22 & 0.67 $\pm$ 0.19 & 1.88 $\pm$ 0.57 & 0.26 $\pm$ 0.13 & 11.28 $\pm$ 3.07 \\
         & RRDPM & 0.65 $\pm$ 0.39 & 0.38 $\pm$ 0.21 & 0.28 $\pm$ 0.18 & 1.03 $\pm$ 0.54 & 0.16 $\pm$ 0.16 & 3.62 $\pm$ 2.47 \\
         & GSRMTL & 0.79 $\pm$ 0.28 & 0.36 $\pm$ 0.13 & 0.20 $\pm$ 0.09 & 0.96 $\pm$ 0.35 & 0.18 $\pm$ 0.13 & \underline{3.59 $\pm$ 1.54} \\
         & JSPSR & 0.70 $\pm$ 0.41 & 0.42 $\pm$ 0.21 & 0.34 $\pm$ 0.15 & 1.12 $\pm$ 0.53 & 0.18 $\pm$ 0.16 & 5.39 $\pm$ 2.40 \\
         & Real-GDSR & 0.58 $\pm$ 0.39 & 0.32 $\pm$ 0.20 & 0.23 $\pm$ 0.14 & 0.85 $\pm$ 0.52 & 0.16 $\pm$ 0.16 & 4.39 $\pm$ 2.54 \\
         & ResDepth & \underline{0.54 $\pm$ 0.38} & \underline{0.28 $\pm$ 0.19} & \underline{0.19 $\pm$ 0.13} & \underline{0.76 $\pm$ 0.50} & \underline{0.15 $\pm$ 0.16} & 3.66 $\pm$ 2.35 \\
         & DA-GDAD (Ours) & \textbf{0.51 $\pm$ 0.36} & \textbf{0.27 $\pm$ 0.18} & \textbf{0.18 $\pm$ 0.13} & \textbf{0.72 $\pm$ 0.49} & \textbf{0.14 $\pm$ 0.16} & \textbf{3.01 $\pm$ 2.41} \\
        \midrule
        \multirow{7}{*}{Vaihingen} & Bicubic & 1.07 $\pm$ 0.29 & 0.72 $\pm$ 0.19 & 0.72 $\pm$ 0.20 & 0.24 $\pm$ 0.06 & 0.26 $\pm$ 0.07 & 12.29 $\pm$ 2.89 \\
         & RRDPM & 0.65 $\pm$ 0.30 & 0.38 $\pm$ 0.17 & 0.30 $\pm$ 0.15 & 0.13 $\pm$ 0.05 & 0.17 $\pm$ 0.09 & 4.37 $\pm$ 2.40 \\
         & GSRMTL & 0.54 $\pm$ 0.29 & 0.31 $\pm$ 0.16 & 0.26 $\pm$ 0.12 & 0.11 $\pm$ 0.05 & \underline{0.13 $\pm$ 0.08} & \underline{3.87 $\pm$ 2.06} \\
         & JSPSR & 0.68 $\pm$ 0.29 & 0.42 $\pm$ 0.16 & 0.38 $\pm$ 0.13 & 0.14 $\pm$ 0.05 & 0.18 $\pm$ 0.08 & 6.14 $\pm$ 2.21 \\
         & Real-GDSR & \underline{0.48 $\pm$ 0.24} & 0.29 $\pm$ 0.12 & 0.25 $\pm$ 0.10 & 0.10 $\pm$ 0.04 & 0.14 $\pm$ 0.07 & 4.33 $\pm$ 1.80 \\
         & ResDepth & 0.49 $\pm$ 0.25 & \underline{0.28 $\pm$ 0.14} & \underline{0.23 $\pm$ 0.11} & \underline{0.09 $\pm$ 0.04} & 0.14 $\pm$ 0.08 & 4.28 $\pm$ 1.90 \\
         & DA-GDAD (Ours) & \textbf{0.43 $\pm$ 0.22} & \textbf{0.25 $\pm$ 0.12} & \textbf{0.21 $\pm$ 0.11} & \textbf{0.08 $\pm$ 0.04} & \textbf{0.12 $\pm$ 0.07} & \textbf{3.26 $\pm$ 1.85} \\
        \bottomrule
    \end{tabular}%
    }
\end{table*}

\begin{table*}[t]
    \caption{Quantitative comparison on the combined test set comprising held-out samples from SWISS, ISPRS Potsdam, and ISPRS Vaihingen at $\times 8$ downsampling.}
    \label{tab:combined_x8}
    \centering
    \scriptsize
    \setlength{\tabcolsep}{4pt}
    \renewcommand{\arraystretch}{1.05}
    \resizebox{\textwidth}{!}{%
    \begin{tabular}{@{}ll*{6}{c}@{}}
        \toprule
        Dataset & Method & RMSE (m) $\downarrow$ & MAE (m) $\downarrow$ & NMAD (m) $\downarrow$ & RMAE (\%) $\downarrow$ & Slope RMSE $\downarrow$ & Normal Angle ($^\circ$) $\downarrow$ \\
        \midrule
        \multirow{7}{*}{Combined} & Bicubic & 1.59 $\pm$ 1.04 & 1.07 $\pm$ 0.72 & 1.02 $\pm$ 0.71 & 1.17 $\pm$ 1.50 & 0.53 $\pm$ 0.47 & 15.28 $\pm$ 7.16 \\
         & RRDPM & 1.43 $\pm$ 1.16 & 0.95 $\pm$ 0.80 & 0.80 $\pm$ 0.79 & 0.94 $\pm$ 1.90 & 0.48 $\pm$ 0.52 & 10.20 $\pm$ 8.31 \\
         & GSRMTL & 1.28 $\pm$ 1.00 & 0.75 $\pm$ 0.57 & 0.59 $\pm$ 0.46 & 0.84 $\pm$ 1.84 & 0.47 $\pm$ 0.44 & 9.23 $\pm$ 6.67 \\
         & JSPSR & 1.24 $\pm$ 1.04 & 0.72 $\pm$ 0.63 & 0.56 $\pm$ 0.51 & 0.74 $\pm$ 2.59 & 0.48 $\pm$ 0.58 & 9.06 $\pm$ 7.48 \\
         & Real-GDSR & 1.21 $\pm$ 1.21 & 0.75 $\pm$ 0.80 & 0.61 $\pm$ 0.75 & \textbf{0.59 $\pm$ 1.37} & 0.44 $\pm$ 0.52 & \underline{8.96 $\pm$ 8.45} \\
         & ResDepth & \underline{1.11 $\pm$ 0.88} & \underline{0.63 $\pm$ 0.52} & \underline{0.48 $\pm$ 0.41} & 0.66 $\pm$ 1.50 & \underline{0.43 $\pm$ 0.44} & 9.35 $\pm$ 6.85 \\
         & DA-GDAD (Ours) & \textbf{1.02 $\pm$ 0.82} & \textbf{0.58 $\pm$ 0.50} & \textbf{0.44 $\pm$ 0.41} & \underline{0.61 $\pm$ 1.35} & \textbf{0.40 $\pm$ 0.43} & \textbf{7.33 $\pm$ 6.92} \\
        \bottomrule
    \end{tabular}%
    }
\end{table*}

\begin{table*}[t]
    \caption{Generalization to unseen synthetic degradations on the SWISS dataset.}
    \label{tab:unseen}
    \centering
    \scriptsize
    \setlength{\tabcolsep}{4pt}
    \renewcommand{\arraystretch}{1.05}
    \resizebox{\textwidth}{!}{%
    \begin{tabular}{@{}ll*{6}{c}@{}}
        \toprule
        Dataset & Method & ID $\downarrow$ & Disk $\downarrow$ & Motion $\downarrow$ & Corr. $\downarrow$ & Mixed $\downarrow$ & OOD Avg. $\downarrow$ \\
        \midrule
        \multirow{7}{*}{SWISS}
         & Bicubic & 2.97 $\pm$ 0.99 & 2.81 $\pm$ 0.92 & 2.77 $\pm$ 0.92 & 3.07 $\pm$ 1.00 & 2.85 $\pm$ 0.90 & 2.88 \\
         & RRDPM & 3.00 $\pm$ 1.01 & 2.85 $\pm$ 0.95 & 2.82 $\pm$ 0.95 & 3.20 $\pm$ 1.00 & 3.00 $\pm$ 0.93 & 2.97 \\
         & GSRMTL & 2.53 $\pm$ 0.93 & 2.41 $\pm$ 1.04 & 2.42 $\pm$ 1.06 & 2.66 $\pm$ 1.01 & 2.60 $\pm$ 1.00 & 2.52 \\
         & JSPSR & 2.64 $\pm$ 1.03 & 2.57 $\pm$ 1.01 & 2.58 $\pm$ 1.03 & 2.85 $\pm$ 0.98 & 2.76 $\pm$ 0.98 & 2.69 \\
         & Real-GDSR & 2.49 $\pm$ 0.94 & 2.41 $\pm$ 0.89 & 2.41 $\pm$ 0.92 & 2.68 $\pm$ 0.89 & 2.58 $\pm$ 0.86 & 2.52 \\
         & ResDepth & \underline{2.27 $\pm$ 0.86} & \underline{2.25 $\pm$ 0.82} & \underline{2.25 $\pm$ 0.85} & \underline{2.56 $\pm$ 0.80} & \underline{2.46 $\pm$ 0.77} & \underline{2.38} \\
         \midrule
         & DA-GDAD (Ours) & \textbf{2.04 $\pm$ 0.79} & \textbf{1.99 $\pm$ 0.77} & \textbf{1.99 $\pm$ 0.80} & \textbf{2.34 $\pm$ 0.74} & \textbf{2.26 $\pm$ 0.72} & \textbf{2.15} \\
        \bottomrule
    \end{tabular}%
    }
\end{table*}

\noindent\textbf{Boundary Localization and Profile Fidelity Analysis.} Fig.~\ref{fig:boundary_profile} compares elevation profiles along the same transect in a representative SWISS scene. Compared with other methods, DA-GDAD preserves sharper elevation transitions at building boundaries while reducing local surface fluctuations. This improvement is consistent with the design of HCAD, which uses calibrated HRSI feature gradients and learned HRSI--DSM structural guidance to limit diffusion across elevation discontinuities while smoothing relatively flat regions. For quantitative evaluation, we use SAM 3~\cite{sam3} to identify building boundaries and their corresponding elevation discontinuities in the reference HRDSM. Position Error measures the displacement between maximum elevation gradients, while Profile SSIM evaluates the similarity of local elevation profiles. As shown in Table~\ref{tab:boundary_width}, DA-GDAD achieves a Position Error of 1.8047 pixels and a Profile SSIM of 0.4596, improving upon the second-best results by 11.0\% and 10.6\%, respectively. These results indicate more accurate boundary localization and better preservation of elevation-profile structures, consistent with the boundary-preserving objective of HCAD.

\begin{table}[H]
    \caption{Comparison of building-boundary position error and 1D elevation-profile SSIM on SWISS.}
    \label{tab:boundary_width}
    \centering
    \begin{tabular}{@{}lcc@{}}
        \toprule
        Method & Position Error (px) $\downarrow$ & Profile SSIM $\uparrow$ \\
        \midrule
        Bicubic & 3.7145 & 0.2487 \\
        RRDPM & 3.6228 & 0.2676 \\
        GSRMTL & 2.0285 & 0.4155 \\
        JSPSR & 2.3526 & 0.3578 \\
        Real-GDSR & 2.1531 & 0.3432 \\
        ResDepth & 2.1365 & 0.3900 \\
        \midrule
        \textbf{DA-GDAD (Ours)} & \textbf{1.8047} & \textbf{0.4596} \\
        \bottomrule
    \end{tabular}
\end{table}

\begin{figure}[t!]
    \centering
    \includegraphics[width=\linewidth,keepaspectratio]{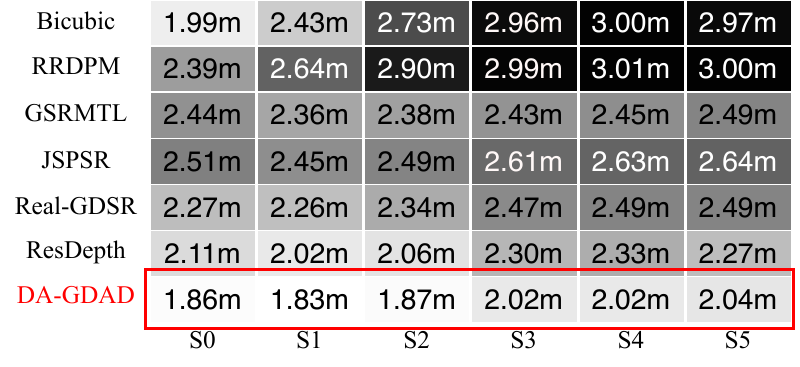}
    \caption{Robustness comparison under six LRDSM degradation settings (S0--S5) on the SWISS dataset. Lower RMSE indicates better reconstruction accuracy.}
    \label{fig:robustness}
\end{figure}
\subsection{Degradation Robustness Analysis}
\noindent\textbf{Reconstruction under Progressively Compounded Degradations.} We evaluate DA-GDAD under six progressively compounded degradation settings (S0--S5) on SWISS, as detailed in the supplementary material. As shown in Fig.~\ref{fig:robustness}, DA-GDAD consistently achieves the lowest RMSE. While bicubic RMSE increases from 1.99 m to 2.97 m, DA-GDAD maintains errors between 1.83 m and 2.04 m, reducing RMSE relative to bicubic by 6.5\% and 31.3\% under S0 and S5, respectively. These results demonstrate accurate DSM reconstruction under diverse compounded degradations.

\noindent\textbf{Generalization to Unseen Synthetic Degradations.} To evaluate generalization beyond the training degradation distribution, we test all methods under four unseen conditions: disk blur, motion blur, spatially correlated noise, and their combination. The original blur or noise components are replaced with unseen mechanisms, while the remaining degradation pipeline is unchanged. All methods use fixed pretrained weights without fine-tuning. As shown in Table~\ref{tab:unseen}, DA-GDAD achieves the lowest RMSE under all four conditions, outperforming the strongest competing method by 8.1\%--11.6\%. These results support the effectiveness of MGDE, which estimates spatially varying degradation from local DSM geometry and adaptively controls HRSI feature injection, allowing the framework to handle degradation types not encountered during training.

\subsection{Ablation Studies} We conduct ablation studies on the SWISS dataset to evaluate the effectiveness of MGDE, BDCSI, anisotropic diffusion, and explicit supervision of degradation maps $\mathbf{Q}$. To ensure fair comparisons under limited computational resources, all experiments use consistent training and inference settings with a reduced batch size and a fixed number of training epochs. As shown in Table~\ref{tab:ablation}, these components collectively improve DSM reconstruction accuracy and geometric detail preservation. Further ablation studies on the internal components of MGDE and BDCSI are provided in the supplementary material.

\begin{table}[t]
    \centering
    \caption{Ablation study of the proposed components on the SWISS dataset.}
    \label{tab:ablation}
    \setlength{\tabcolsep}{2pt}
    \renewcommand{\arraystretch}{1.1}
    \begin{tabular*}{\columnwidth}{@{\extracolsep{\fill}}cccccc@{}}
        \toprule
        MGDE & \shortstack{Q\\Sup.} & BDCSI & \shortstack{Diffu-\\sion} & \shortstack{RMSE (m)$\downarrow$} & \shortstack{MAE (m)$\downarrow$} \\
        \midrule
        -- & -- & -- & -- & 2.30 $\pm$ 0.71 & 1.34 $\pm$ 0.53 \\
        $\checkmark$ & -- & -- & -- & 2.21 $\pm$ 0.81 & 1.32 $\pm$ 0.44 \\
        $\checkmark$ & $\checkmark$ & -- & -- & 2.17 $\pm$ 0.80 & 1.30 $\pm$ 0.55 \\
        $\checkmark$ & $\checkmark$ & $\checkmark$ & -- & 2.15 $\pm$ 0.81 & 1.27 $\pm$ 0.52 \\
        $\checkmark$ & -- & $\checkmark$ & $\checkmark$ & 2.13 $\pm$ 0.82 & 1.26 $\pm$ 0.54  \\
        \midrule
        $\checkmark$ & $\checkmark$ & $\checkmark$ & $\checkmark$ & 2.09 $\pm$ 0.82 & 1.25 $\pm$ 0.53  \\
        \bottomrule
    \end{tabular*}
\end{table}

\section{Conclusion}
We propose DA-GDAD, a degradation-aware HRSI-guided DSM super-resolution framework that improves elevation reconstruction accuracy and geometric structure preservation through multi-scale degradation-aware fusion, bidirectional cross-scale interaction, and anisotropic diffusion. Experimental results demonstrate improved quantitative and qualitative performance, particularly in preserving building boundaries and local elevation details. However, the dual-stream encoders and additional ResNet-50-based U-Net increase model complexity, which remains a key limitation.

\section*{LLM Usage Statement}
The core research design, code development, experimental verification, and result analysis of this study were all independently completed by the authors. Only during the final drafting stage, the English expression of the paper was corrected for grammar and optimized for sentence fluency using a designated LLM tool. No changes were made to any core academic viewpoints, experimental data, or method descriptions.

{
    \small
    \bibliographystyle{ieeenat_fullname}
    \bibliography{main}
}

\clearpage
\maketitlesupplementary
\appendix

\section{Additional Degradation Details}
\label{sec:supp_degradation}
\begin{figure*}[t]
    \centering
    \includegraphics[width=\textwidth,height=0.47\textwidth,keepaspectratio]{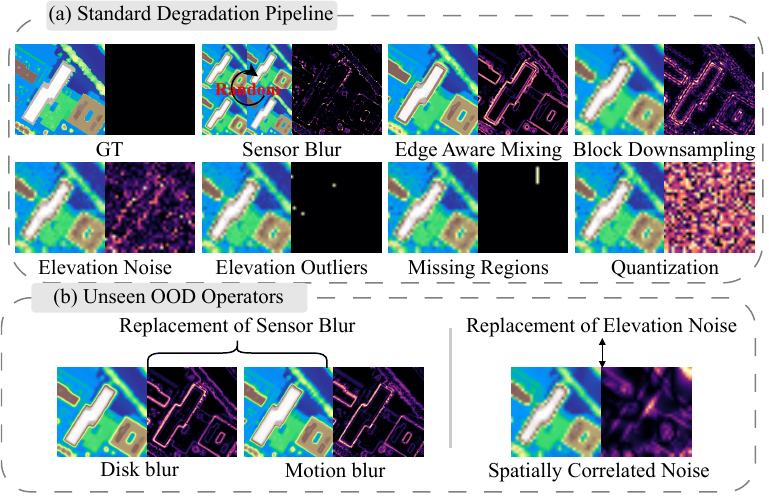}
    \caption{Standard DSM degradation stages (a) and OOD substitutions (b): disk or motion blur replaces sensor blur, and correlated noise replaces independent elevation noise. For each stage in (a), the accompanying error map shows the elevation difference from the output of the preceding stage.}
    \label{fig:degradation_pipeline}
\end{figure*}

\subsection{Standard DSM Degradation Pipeline}

To synthesize LRDSM with spatially varying degradations, we apply the sequence in Fig.~\ref{fig:degradation_pipeline}, informed by synthetic degradation modeling for blind SR~\cite{supp_bsrgan,supp_realesrgan}. Invalid HRDSM elevations are filled using local mean values. For each pixel $p$, we compute gradient magnitude $G(p)$ and roughness $R(p)$:
\begin{equation}
\begin{aligned}
G(p) &= \sqrt{(\nabla_x\mathbf{D}_h(p))^2+(\nabla_y\mathbf{D}_h(p))^2},\\
R(p) &= \sqrt{\frac{1}{|\mathcal{N}_p|}\sum_{q\in\mathcal{N}_p}(\mathbf{D}_h(q)-\bar{\mathbf{D}}_h(p))^2},
\end{aligned}
\label{eq:supp_geometry}
\end{equation}
where $\nabla_x$ and $\nabla_y$ are Sobel gradients, $\mathcal{N}_p$ is a $9\times9$ neighborhood, and $\bar{\mathbf{D}}_h(p)$ is its mean elevation. Percentile-normalized gradients undergo dilation and Gaussian smoothing to produce edge weights $E\in[0,1]$; roughness is also normalized to $[0,1]$.

We randomly apply Gaussian, anisotropic Gaussian, box, or median blur to obtain $\mathbf{D}_b$, with $\sigma_b\sim U(0.45s,1.0s)$. Anisotropic scales and box/median kernel sizes follow the sampled scale. We then blend $\mathbf{D}_b$ with a DSM subjected to stronger Gaussian smoothing $\mathbf{D}_e$ near elevation edges:
\begin{equation}
\mathbf{D}_m(p)=(1-\alpha E(p))\mathbf{D}_b(p)+\alpha E(p)\mathbf{D}_e(p),
\label{eq:supp_edge_mixing}
\end{equation}
where $\alpha\sim U(0.55,0.90)$ and $\mathbf{D}_e$ uses Gaussian scale $2\sigma_b$, increasing smoothing around discontinuities.

We downsample the mixed DSM by block aggregation:
\begin{equation}
\mathbf{D}_l^{(0)}=\mathcal{A}_s(\mathbf{D}_m),
\label{eq:supp_downsampling}
\end{equation}
where $\mathcal{A}_s$ aggregates blocks with a downsampling factor of $s$ using mean, median, or percentile operators with probabilities of 0.7, 0.2, and 0.1, respectively. The percentile is sampled from $U(60,80)$.

We add roughness- and edge-dependent elevation noise:
\begin{equation}
\begin{aligned}
\sigma_n(p)&=\beta_0+\beta_r R_l(p)+\beta_e E_l(p),\\
\mathbf{D}_l^{(1)}(p)&=\mathbf{D}_l^{(0)}(p)+\sigma_n(p)\epsilon(p),
\end{aligned}
\label{eq:supp_noise}
\end{equation}
where $R_l$ and $E_l$ are resized geometry maps, $\epsilon(p)\sim\mathcal{N}(0,1)$, and $\beta_0$, $\beta_r$, $\beta_e$ weight the base, roughness, and edge noise components.

We then introduce sparse signed elevation outliers, simulate small missing regions and fill them locally, and quantize heights:
\begin{equation}
\mathbf{D}_l=\Delta\cdot\operatorname{round}\left(\frac{\mathcal{F}_{\mathcal{M}}(\mathbf{D}_l^{(1)}+\mathbf{O})}{\Delta}\right),
\label{eq:supp_quantization}
\end{equation}
where $\mathbf{O}$ denotes outliers, $\mathcal{F}_{\mathcal{M}}$ denotes missing-region simulation and filling, and $\Delta$ is the quantization interval. Table~\ref{tab:degradation_parameters} specifies all parameter ranges.

\noindent\textbf{Progressively Compounded Degradations (S0--S5).} For the robustness experiment in Sec.~4.3 of the main paper, S0--S5 cumulatively add operations in the order shown in Table~\ref{tab:supp_degradation_levels}. Blur and edge mixing precede downsampling; noise, outliers, missing regions, and quantization follow it.

\begin{table}[t]
    \caption{Cumulative degradation settings (S0--S5).}
    \label{tab:supp_degradation_levels}
    \centering
    \small
    \setlength{\tabcolsep}{3pt}
    \renewcommand{\arraystretch}{1.15}
    \begin{tabular}{@{}p{0.16\columnwidth}p{0.76\columnwidth}@{}}
        \toprule
        Setting & Enabled Degradation Operations \\
        \midrule
        S0 & Block downsampling only \\
        S1 & S0 + Sensor blur \\
        S2 & S1 + Edge-aware elevation mixing \\
        S3 & S2 + Spatially varying elevation noise \\
        S4 & S3 + Sparse elevation outliers \\
        S5 & S4 + Missing regions + Quantization \\
        \bottomrule
    \end{tabular}
\end{table}

\begin{table*}[t]
\centering
\caption{Parameters of the standard and OOD DSM degradation pipelines. $U(a,b)$ denotes uniform sampling, and $s$ is the downsampling factor.}
\label{tab:degradation_parameters}
\small
\begin{tabular}{@{}llp{0.63\textwidth}@{}}
\toprule
Type & Component & Parameter Settings \\
\midrule
\multirow{9}{*}{Standard}
& Invalid filling & Local mean filter: $5\times5$ \\
& Geometry maps & Roughness window: $9\times9$; edge smoothing $\sigma=0.8$; dilation: 1 iteration \\
& Sensor blur & Gaussian / anisotropic / box / median; $\sigma_b\sim U(0.45s,1.0s)$ \\
& Edge mixing & $\alpha\sim U(0.55,0.90)$; additional Gaussian blur scale: $2\sigma_b$ \\
& Downsampling & Mean (0.7), median (0.2), percentile (0.1); percentile $\sim U(60,80)$ \\
& Elevation noise & $\beta_0\sim U(0.3,0.8)$, $\beta_r\sim U(0.8,2.0)$, $\beta_e\sim U(0.5,1.5)$ \\
& Elevation outliers & Probability $\sim U(0.001,0.01)$; height offset magnitude $\sim U(1,5)$ m \\
& Missing regions & Probability $\sim U(0.001,0.01)$; region size: 1--6 pixels; filling: $5\times5$ \\
& Quantization & Height interval $\Delta\sim U(0.2,1.0)$ m \\
\midrule
\multirow{4}{*}{OOD}
& Disk blur & Circular kernel radii: 4 and 8 pixels \\
& Motion blur & Kernel lengths: 9 and 17 pixels; orientations $\sim U(0^\circ,180^\circ)$ \\
& Correlated noise & Gaussian correlation scales: 2 and 5 pixels \\
& Mixed degradation & Motion blur combined with spatially correlated noise \\
\bottomrule
\end{tabular}
\end{table*}

\subsection{Out-of-Distribution Degradation}

We test four unseen degradations: disk blur, motion blur, correlated noise, and a combination of motion blur and correlated noise. Only the corresponding blur or noise operator is replaced in the single-degradation settings; both operators are replaced in the mixed setting; other standard operations remain fixed (Fig.~\ref{fig:degradation_pipeline}).

For OOD blur, two kernels are blended with spatially varying weights:
\begin{equation}
\begin{aligned}
\mathbf{D}_b^{\mathrm{OOD}}(p)
=&\,(1-W_b(p))(\mathbf{K}_1*\mathbf{D}_h)(p)\\
&+W_b(p)(\mathbf{K}_2*\mathbf{D}_h)(p).
\end{aligned}
\label{eq:supp_ood_blur}
\end{equation}
Here $*$ is convolution and $W_b(p)\in[0,1]$ is a smooth random map. Disk kernels have radii 4 and 8 pixels; motion kernels have lengths 9 and 17 pixels and independent orientations sampled from $U(0^\circ,180^\circ)$.

For correlated noise, we smooth two independent Gaussian fields at different scales and blend them spatially:
\begin{equation}
\begin{aligned}
Z_i(p)&=(\mathcal{G}_{\sigma_i}*\epsilon_i)(p),\quad i\in\{1,2\},\\
Z_c(p)&=(1-W_n(p))Z_1(p)+W_n(p)Z_2(p),\\
\epsilon_c(p)&=\frac{Z_c(p)-\mu_c}{\max(\sigma_c,\varepsilon)},
\end{aligned}
\label{eq:supp_ood_correlated}
\end{equation}
where $\epsilon_i\sim\mathcal{N}(0,1)$, $\sigma_1=2$ and $\sigma_2=5$ pixels, $W_n$ is a smooth blending map, and $\mu_c,\sigma_c$ are the mean and standard deviation of $Z_c$. The normalized field replaces $\epsilon$ in Eq.~\ref{eq:supp_noise}:
\begin{equation}
\mathbf{D}_l^{(1,\mathrm{OOD})}(p)=\mathbf{D}_l^{(0,\mathrm{OOD})}(p)+\sigma_n(p)\epsilon_c(p).
\label{eq:supp_ood_noise}
\end{equation}
The mixed setting combines motion blur and correlated noise. Under all four OOD settings, models are evaluated using fixed pretrained weights without fine-tuning. The corresponding parameters are listed in Table~\ref{tab:degradation_parameters}.

\section{Additional Implementation Details}
\label{sec:supp_implementation}

\noindent\textbf{Network Configuration.} Two ImageNet-pretrained ResNet-34 encoders~\cite{ref-ResNet} process HRSI and DSM. The DSM encoder accepts single-channel inputs, with its first-layer weights initialized by averaging the corresponding pretrained HRSI encoder weights across the input-channel dimension:
\begin{equation}
W^{\mathrm{DSM}}_{o,1,u,v}=\frac{1}{3}\sum_{c=1}^{3}W^{\mathrm{HRSI}}_{o,c,u,v},
\label{eq:supp_dsm_init}
\end{equation}
where $W^{\mathrm{HRSI}}$ and $W^{\mathrm{DSM}}$ are three-channel and one-channel filter weights. Bicubically upsampled LRDSM is mean-centered and divided by a fixed elevation scale of 8.0 across all scaling factors. MGDE contains GDD, MRFE, and CDA; BDCSI uses 128 interaction channels. Four residual blocks precede progressive decoding. Guided anisotropic diffusion~\cite{supp_perona,DADA} uses a U-Net with an ImageNet-pretrained ResNet-50 encoder, 1024 iterations, step size 0.24, and initial $K=0.03$. The HRSI-guided branch initializes relative scale and edge-suppression weights to 1.0 and 0.25.

\noindent\textbf{Training Configuration.} We train our model using PyTorch 2.5.1 on one 16 GB NVIDIA Tesla V100 per run, for 300 epochs with batch size 6 and $256\times256$ crops. AdamW~\cite{supp_adamw} uses learning rates $1\times10^{-5}$, $5\times10^{-5}$, and $1\times10^{-4}$ for the HRSI encoder, DSM encoder, and remaining modules, respectively; weight decay is $1\times10^{-5}$. StepLR scales the rates by 0.9 every 100 epochs, and gradient norms are clipped to 1.0. The HRSI stem and first residual layer are frozen for five epochs, then jointly optimized. Synchronized D4 rotations and reflections are applied to all modalities. The random seed is set to 12345; scale-dependent parameters are adjusted for $\times4$, $\times8$, and $\times16$.

\noindent\textbf{Loss Functions and Supervision.} The overall training objective comprises four loss terms for elevation RMSE, surface normal consistency, profile shape consistency, and multi-scale degradation map supervision:
\begin{equation}
\begin{aligned}
\mathcal{L}_{\mathrm{total}}={}&\mathcal{L}_{\mathrm{RMSE}}
+\lambda_n\mathcal{L}_{\mathrm{normal}}\\
&+\lambda_p\mathcal{L}_{\mathrm{profile}}
+\lambda_q\mathcal{L}_{Q}.
\end{aligned}
\label{eq:supp_total_loss}
\end{equation}
We set $\lambda_n=0.5$, $\lambda_p=1.0$, and $\lambda_q=1.0$. RMSE uses valid pixels; the normal loss applies cosine similarity to Sobel-derived normals with unit pixel spacing. The profile loss compares cumulative distributions of locally normalized gradient profiles around edges whose gradient magnitudes exceed the 90th percentile of the reference gradient magnitudes. Its radius is $s$, with at most 64 windows per image and direction.

The degradation target is the normalized absolute error between bicubically upsampled LRDSM and HRDSM:
\begin{equation}
\mathbf{Q}^{*}=\operatorname{clip}\left(
\frac{|\operatorname{Bicubic}(\mathbf{D}_l)-\mathbf{D}_h|}{T_q},0,1
\right),
\label{eq:supp_q_target}
\end{equation}
where $T_q$ is the 95th percentile of valid training-split absolute errors, estimated with a two-pass histogram over uncropped, unaugmented data separately for each dataset and scale. Validation and test samples are excluded. Validity-aware average pooling yields four supervision scales:
\begin{equation}
\mathcal{L}_{Q}=\frac{1}{4}\sum_{k\in\{2,4,8,16\}}
\operatorname{MSE}_{\mathcal{M}_k}
\left(\mathbf{Q}_k,\mathbf{Q}^{*}_k\right),
\label{eq:supp_q_loss}
\end{equation}
where $\mathbf{Q}_k$ and $\mathbf{Q}^{*}_k$ are predicted and target maps, and $\mathcal{M}_k$ is the scale-specific validity mask. Gradients from the reconstruction losses are prevented from propagating into MGDE, which is supervised exclusively by $\mathcal{L}_Q$. The predicted degradation maps guide feature fusion and cross-scale interaction.

\noindent\textbf{Model Selection and Evaluation.} We evaluate the model after each epoch using deterministic validation crops and select the checkpoint with the lowest validation RMSE. Inference requires only HRSI and LRDSM; HRDSM is used for supervision and evaluation.

\section{Additional Quantitative Comparisons}
\label{sec:supp_quantitative}

\subsection{Datasets and Data Preparation}
We use three datasets for evaluation: SWISS, ISPRS Potsdam, and ISPRS Vaihingen. Further details on their geographic coverage and data preparation are provided below.

\begin{figure}[t]
    \centering
    \includegraphics[width=\linewidth]{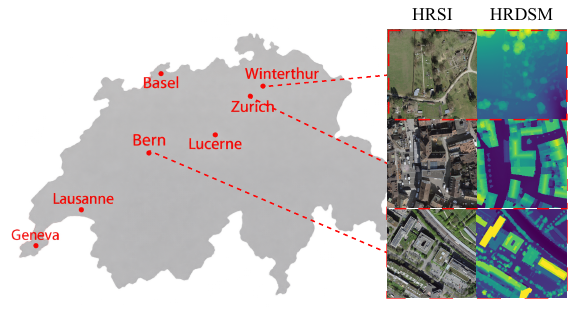}
    \caption{Paired HRSI and HRDSM samples from Winterthur (top), Zurich (middle), and Bern (bottom), illustrating varied urban geometry and vegetation.}
    \label{fig:swiss_regions}
\end{figure}

\begin{figure}[t]
    \centering
    \includegraphics[width=\linewidth,height=0.6\linewidth,keepaspectratio]{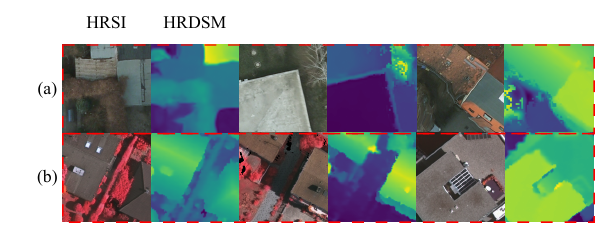}
    \caption{Representative HRSI and HRDSM samples from ISPRS Potsdam (a) and Vaihingen (b).}
    \label{fig:potsvai_regions}
\end{figure}

\noindent\textbf{SWISS.} The SWISS dataset provides 0.5 m airborne LiDAR-derived DSMs from three Swiss regions: Winterthur, Zurich, and Bern. These regions cover diverse building structures and vegetation distributions, as shown in Fig.~\ref{fig:swiss_regions}.

\noindent\textbf{Potsdam.} The ISPRS Potsdam dataset provides 5 cm aerial imagery and DSMs. We divide the original $6000\times6000$ images into aligned HRSI--HRDSM patches, as shown in Fig.~\ref{fig:potsvai_regions}(a).

\noindent\textbf{Vaihingen.} The ISPRS Vaihingen dataset has a ground sampling distance of approximately 9 cm. We use three-channel false-color HRSI (NIR, red, and green), as shown in Fig.~\ref{fig:potsvai_regions}(b).

\noindent\textbf{Data Preparation.} We prepare aligned $512\times512$ HRSI--HRDSM patches and generate LRDSM at $\times4$, $\times8$, and $\times16$ following the degradation procedure described in Sec.~\ref{sec:supp_degradation}. Training uses aligned $256\times256$ HRSI--HRDSM crops and $\frac{256}{s}\times\frac{256}{s}$ LRDSM crops, with downsampling factor $s$.

\subsection{Evaluation Protocol}
\label{sec:supp_evaluation}

\noindent\textbf{Reconstruction Metrics.} We report RMSE, MAE, NMAD, RMAE, Slope RMSE, and Normal Angle against valid HRDSM pixels. Let $\hat{\mathbf{D}}_h$ and $\mathbf{D}_h$ be predicted and reference DSMs, $\Omega$ the valid-pixel set, $N=|\Omega|$, and $e(p)=\hat{\mathbf{D}}_h(p)-\mathbf{D}_h(p)$. The elevation-error metrics are:
\begin{equation}
\begin{aligned}
\mathrm{RMSE} &= \sqrt{\frac{1}{N}\sum_{p\in\Omega}e(p)^2},\\
\mathrm{MAE} &= \frac{1}{N}\sum_{p\in\Omega}|e(p)|,\\
\mathrm{RMAE} &= 100\frac{\sum_{p\in\Omega}|e(p)|}{\sum_{p\in\Omega}|\mathbf{D}_h(p)|+\varepsilon},
\end{aligned}
\label{eq:supp_elevation_metrics}
\end{equation}
where $\varepsilon=10^{-12}$ avoids division by zero. For robust error dispersion, NMAD~\cite{supp_nmad} is:
\begin{equation}
\mathrm{NMAD}=1.4826\,\operatorname{median}_{p\in\Omega}|e(p)-\tilde{e}|,
\label{eq:supp_nmad}
\end{equation}
where $\tilde{e}=\operatorname{median}_{p\in\Omega}e(p)$.

Slope RMSE compares Sobel gradient magnitudes, with $3\times3$ kernels normalized by 8 and $S(\mathbf{D})=\sqrt{(\nabla_x\mathbf{D})^2+(\nabla_y\mathbf{D})^2}$:
\begin{equation}
\mathrm{SlopeRMSE}=\sqrt{\frac{1}{N}\sum_{p\in\Omega}
\left[S(\hat{\mathbf{D}}_h)(p)-S(\mathbf{D}_h)(p)\right]^2}.
\label{eq:supp_slope_rmse}
\end{equation}
Normal Angle compares unit surface normals constructed from DSM gradients:
\begin{equation}
\mathbf{n}_{\mathbf{D}}(p)=
\frac{(-\nabla_x\mathbf{D}(p),-\nabla_y\mathbf{D}(p),1)}
{\sqrt{(\nabla_x\mathbf{D}(p))^2+(\nabla_y\mathbf{D}(p))^2+1}}.
\label{eq:supp_surface_normal}
\end{equation}
The mean angular error is:
\begin{equation}
\begin{aligned}
\mathrm{NormalAngle}
=\frac{180}{\pi|\Omega_n|}
\sum_{p\in\Omega_n}
\arccos\left(
\mathbf{n}_{\hat{\mathbf{D}}_h}(p)
\cdot\mathbf{n}_{\mathbf{D}_h}(p)
\right),
\end{aligned}
\label{eq:supp_normal_angle}
\end{equation}
where $\Omega_n$ denotes pixels with fully valid $3\times3$ neighborhoods. We clamp the dot product to $[-1,1]$ before $\arccos$ and use reflect-padded Sobel gradients with unit pixel spacing, as in training. Normal Angle is in degrees; Slope RMSE measures gradient-magnitude, not slope-angle, differences. We compute each metric independently for every test sample and report the mean and standard deviation of the resulting values across the test set.

\noindent\textbf{Statistical Aggregation.} Each metric is first computed independently for every test sample using its valid pixels. For a given metric, let $m_i$ denote the value on test sample $i$, and let $K$ be the number of samples with finite metric values. The sample-wise results are summarized by their arithmetic mean $\mu_m$ and population standard deviation $\sigma_m$:
\begin{equation}
\begin{aligned}
\mu_m &= \frac{1}{K}\sum_{i=1}^{K}m_i,\\
\sigma_m &= \sqrt{\frac{1}{K}\sum_{i=1}^{K}(m_i-\mu_m)^2}.
\end{aligned}
\label{eq:supp_metric_mean_std}
\end{equation}
Results are reported as $\mu_m\pm\sigma_m$ for each metric. In particular, the mean RMSE is obtained by averaging the RMSE values calculated separately for individual test samples, rather than by pooling the squared errors of all test pixels. The standard deviation describes performance variation across test samples, not variation across independent training runs.

\noindent\textbf{Building-Boundary Evaluation.} On SWISS, we measure boundary position error and 1D Profile SSIM. Full $512\times512$ predictions use overlapping $256\times256$ crops, stride 128, and Hann-weighted blending. SAM 3~\cite{sam3} generates candidate building masks from HRSI using the text prompt ``building''; reference HRDSM gradients determine the evaluated elevation discontinuities.

Horizontal and vertical profiles are sampled every eight pixels. Mask transitions are matched to the strongest reference gradient within four pixels. We retain profiles with positive and finite elevations, at least 3 m reference height change, and stable elevations on either side, using identical reference candidates for every method.

For boundary $j$ at reference position $p_j$, the predicted position $\hat{p}_j$ maximizes absolute profile gradient within eight pixels. Mean position error (pixels) is:
\begin{equation}
E_{\mathrm{pos}}=\frac{1}{M}\sum_{j=1}^{M}|\hat{p}_j-p_j|,
\label{eq:supp_position_error}
\end{equation}
where $M$ denotes the number of valid boundary profiles.

For profile-shape evaluation, we extract 33 points centered on each reference boundary and normalize both profiles by the reference side medians:
\begin{equation}
\begin{aligned}
P_j^{\mathrm{ref}}(t)&=\frac{z_j^{\mathrm{ref}}(t)-h_j^-}{h_j^+-h_j^-},\\
P_j^{\mathrm{pred}}(t)&=\frac{z_j^{\mathrm{pred}}(t)-h_j^-}{h_j^+-h_j^-},
\end{aligned}
\label{eq:supp_profile_normalization}
\end{equation}
where $t\in[p_j-16,p_j+16]$, with reference side medians $h_j^-$ and $h_j^+$. We compute a 1D adaptation of SSIM~\cite{supp_ssim} with seven-point windows and a fixed data range of 1.0:
\begin{equation}
\mathrm{ProfileSSIM}=\frac{1}{M}
\sum_{j=1}^{M}
\operatorname{SSIM}\left(P_j^{\mathrm{ref}},P_j^{\mathrm{pred}}\right).
\label{eq:supp_profile_ssim}
\end{equation}
Both metrics are averaged over valid test profiles; lower position error and higher 1D Profile SSIM are better.

\subsection{Quantitative Results at $\times4$ and $\times16$}

Tables~\ref{tab:supp_x4} and~\ref{tab:supp_x16} extend the main-paper $\times8$ benchmark to $\times4$ and $\times16$ on all three test sets. Values are mean $\pm$ standard deviation, ranked according to their mean values. DA-GDAD remains competitive in elevation and surface-geometry metrics across scales.

\begin{table*}[t]
    \caption{Quantitative comparison on the independent test sets of SWISS, ISPRS Potsdam, and ISPRS Vaihingen at $\times 4$ downsampling. Results are reported as mean $\pm$ standard deviation across test samples. Bold and underlined values indicate the best and second-best mean values, respectively. $\downarrow$ indicates that lower values are better.}
    \label{tab:supp_x4}
    \centering
    \scriptsize
    \setlength{\tabcolsep}{4pt}
    \renewcommand{\arraystretch}{1.05}
    \resizebox{\textwidth}{!}{%
    \begin{tabular}{@{}ll*{6}{c}@{}}
        \toprule
        Dataset & Method & RMSE (m) $\downarrow$ & MAE (m) $\downarrow$ & NMAD (m) $\downarrow$ & RMAE (\%) $\downarrow$ & Slope RMSE $\downarrow$ & Normal Angle ($^\circ$) $\downarrow$ \\
        \midrule
        \multirow{7}{*}{SWISS} & Bicubic & 2.26 $\pm$ 0.72 & 1.45 $\pm$ 0.47 & 1.20 $\pm$ 0.44 & 0.28 $\pm$ 0.09 & 1.10 $\pm$ 0.42 & 27.66 $\pm$ 4.72 \\
         & RRDPM & 1.94 $\pm$ 0.67 & 1.17 $\pm$ 0.44 & 0.85 $\pm$ 0.46 & 0.23 $\pm$ 0.08 & 1.02 $\pm$ 0.40 & \underline{16.72 $\pm$ 5.27} \\
         & GSRMTL & 1.94 $\pm$ 0.74 & 1.05 $\pm$ 0.44 & 0.67 $\pm$ 0.37 & 0.20 $\pm$ 0.08 & 1.00 $\pm$ 0.42 & 17.19 $\pm$ 5.30 \\
         & JSPSR & 1.91 $\pm$ 0.73 & 1.02 $\pm$ 0.42 & 0.64 $\pm$ 0.33 & 0.20 $\pm$ 0.08 & 1.01 $\pm$ 0.42 & 16.95 $\pm$ 5.04 \\
         & Real-GDSR & 1.95 $\pm$ 0.71 & 1.10 $\pm$ 0.43 & 0.78 $\pm$ 0.37 & 0.22 $\pm$ 0.08 & 1.03 $\pm$ 0.42 & 20.85 $\pm$ 5.30 \\
         & ResDepth & \underline{1.73 $\pm$ 0.64} & \underline{0.92 $\pm$ 0.38} & \underline{0.58 $\pm$ 0.30} & \underline{0.18 $\pm$ 0.07} & \underline{0.91 $\pm$ 0.37} & 17.00 $\pm$ 4.79 \\
         & DA-GDAD (Ours) & \textbf{1.55 $\pm$ 0.61} & \textbf{0.83 $\pm$ 0.37} & \textbf{0.53 $\pm$ 0.31} & \textbf{0.16 $\pm$ 0.07} & \textbf{0.84 $\pm$ 0.36} & \textbf{14.58 $\pm$ 4.88} \\
        \midrule
        \multirow{7}{*}{Potsdam} & Bicubic & 0.95 $\pm$ 0.30 & 0.63 $\pm$ 0.18 & 0.63 $\pm$ 0.17 & 1.73 $\pm$ 0.50 & 0.42 $\pm$ 0.13 & 17.92 $\pm$ 4.06 \\
         & RRDPM & 0.48 $\pm$ 0.30 & 0.28 $\pm$ 0.16 & 0.21 $\pm$ 0.13 & 0.75 $\pm$ 0.42 & 0.14 $\pm$ 0.15 & \underline{3.32 $\pm$ 2.26} \\
         & GSRMTL & 0.49 $\pm$ 0.20 & 0.31 $\pm$ 0.15 & 0.22 $\pm$ 0.13 & 0.79 $\pm$ 0.32 & 0.15 $\pm$ 0.16 & 3.90 $\pm$ 2.60 \\
         & JSPSR & 0.52 $\pm$ 0.30 & 0.31 $\pm$ 0.15 & 0.26 $\pm$ 0.10 & 0.84 $\pm$ 0.39 & 0.17 $\pm$ 0.15 & 5.96 $\pm$ 2.21 \\
         & Real-GDSR & 0.42 $\pm$ 0.26 & 0.22 $\pm$ 0.11 & 0.16 $\pm$ 0.10 & 0.66 $\pm$ 0.31 & \underline{0.12 $\pm$ 0.11} & 3.33 $\pm$ 2.61 \\
         & ResDepth & \underline{0.39 $\pm$ 0.28} & \underline{0.20 $\pm$ 0.13} & \underline{0.14 $\pm$ 0.08} & \underline{0.54 $\pm$ 0.34} & 0.13 $\pm$ 0.14 & 3.74 $\pm$ 2.12 \\
         & DA-GDAD (Ours) & \textbf{0.35 $\pm$ 0.27} & \textbf{0.18 $\pm$ 0.12} & \textbf{0.12 $\pm$ 0.07} & \textbf{0.48 $\pm$ 0.33} & \textbf{0.10 $\pm$ 0.14} & \textbf{2.61 $\pm$ 2.19} \\
        \midrule
        \multirow{7}{*}{Vaihingen} & Bicubic & 1.01 $\pm$ 0.25 & 0.68 $\pm$ 0.17 & 0.69 $\pm$ 0.18 & 0.23 $\pm$ 0.06 & 0.44 $\pm$ 0.10 & 19.55 $\pm$ 4.10 \\
         & RRDPM & 0.46 $\pm$ 0.20 & 0.27 $\pm$ 0.12 & 0.21 $\pm$ 0.10 & 0.09 $\pm$ 0.03 & 0.15 $\pm$ 0.08 & 3.85 $\pm$ 2.06 \\
         & GSRMTL & \underline{0.33 $\pm$ 0.18} & \underline{0.18 $\pm$ 0.10} & \underline{0.15 $\pm$ 0.08} & \underline{0.06 $\pm$ 0.03} & \underline{0.11 $\pm$ 0.06} & \underline{2.93 $\pm$ 1.64} \\
         & JSPSR & 0.49 $\pm$ 0.19 & 0.30 $\pm$ 0.10 & 0.27 $\pm$ 0.08 & 0.10 $\pm$ 0.03 & 0.16 $\pm$ 0.06 & 6.42 $\pm$ 1.80 \\
         & Real-GDSR & 0.35 $\pm$ 0.16 & 0.20 $\pm$ 0.09 & 0.16 $\pm$ 0.07 & 0.07 $\pm$ 0.03 & 0.12 $\pm$ 0.06 & 3.89 $\pm$ 1.61 \\
         & ResDepth & 0.36 $\pm$ 0.17 & 0.20 $\pm$ 0.09 & 0.16 $\pm$ 0.07 & 0.07 $\pm$ 0.03 & 0.12 $\pm$ 0.06 & 4.03 $\pm$ 1.62 \\
         & DA-GDAD (Ours) & \textbf{0.31 $\pm$ 0.15} & \textbf{0.17 $\pm$ 0.08} & \textbf{0.14 $\pm$ 0.07} & \textbf{0.06 $\pm$ 0.03} & \textbf{0.11 $\pm$ 0.06} & \textbf{2.91 $\pm$ 1.60} \\
        \bottomrule
    \end{tabular}%
    }
\end{table*}

\noindent\textbf{Results at $\times4$.} DA-GDAD gives the lowest RMSE on SWISS, Potsdam, and Vaihingen (1.55, 0.35, and 0.31 m), improving on the next-best values by 10.4\%, 10.3\%, and 6.1\%, respectively. It also achieves the best results in MAE, NMAD, and Normal Angle; some RMAE and Slope RMSE values are tied at reported precision.

\noindent\textbf{Results at $\times16$.} DA-GDAD achieves the best results across all six metrics on SWISS and Potsdam, reducing RMSE by 11.9\% and 4.2\% against the best competing methods. On Vaihingen, its 0.61 m RMSE and 3.67$^\circ$ Normal Angle are best; RMAE and Slope RMSE tie Real-GDSR at reported precision.

\begin{table*}[t]
    \caption{Quantitative comparison on the independent test sets of SWISS, ISPRS Potsdam, and ISPRS Vaihingen at $\times 16$ downsampling. Results are reported as mean $\pm$ standard deviation across test samples. Bold and underlined values indicate the best and second-best mean values, respectively. $\downarrow$ indicates that lower values are better.}
    \label{tab:supp_x16}
    \centering
    \scriptsize
    \setlength{\tabcolsep}{4pt}
    \renewcommand{\arraystretch}{1.05}
    \resizebox{\textwidth}{!}{%
    \begin{tabular}{@{}ll*{6}{c}@{}}
        \toprule
        Dataset & Method & RMSE (m) $\downarrow$ & MAE (m) $\downarrow$ & NMAD (m) $\downarrow$ & RMAE (\%) $\downarrow$ & Slope RMSE $\downarrow$ & Normal Angle ($^\circ$) $\downarrow$ \\
        \midrule
        \multirow{7}{*}{SWISS} & Bicubic & 4.06 $\pm$ 1.42 & 3.03 $\pm$ 1.22 & 3.33 $\pm$ 1.76 & 0.59 $\pm$ 0.21 & 1.31 $\pm$ 0.53 & 23.12 $\pm$ 6.43 \\
         & RRDPM & 4.08 $\pm$ 1.39 & 3.03 $\pm$ 1.23 & 3.17 $\pm$ 1.78 & 0.59 $\pm$ 0.22 & 1.32 $\pm$ 0.52 & 20.86 $\pm$ 6.71 \\
         & GSRMTL & 3.10 $\pm$ 1.30 & 2.06 $\pm$ 0.94 & 1.84 $\pm$ 1.04 & 0.40 $\pm$ 0.16 & 1.14 $\pm$ 0.50 & 19.78 $\pm$ 6.45 \\
         & JSPSR & \underline{2.95 $\pm$ 1.24} & \underline{1.86 $\pm$ 0.85} & \underline{1.54 $\pm$ 0.88} & \underline{0.36 $\pm$ 0.15} & 1.15 $\pm$ 0.50 & \underline{19.57 $\pm$ 6.50} \\
         & Real-GDSR & 3.06 $\pm$ 1.25 & 1.98 $\pm$ 0.89 & 1.75 $\pm$ 0.94 & 0.39 $\pm$ 0.15 & 1.21 $\pm$ 0.50 & 22.27 $\pm$ 6.78 \\
         & ResDepth & 3.00 $\pm$ 1.20 & 1.90 $\pm$ 0.85 & 1.57 $\pm$ 0.91 & 0.37 $\pm$ 0.15 & \underline{1.14 $\pm$ 0.49} & 21.08 $\pm$ 6.37 \\
         & DA-GDAD (Ours) & \textbf{2.60 $\pm$ 1.05} & \textbf{1.68 $\pm$ 0.75} & \textbf{1.44 $\pm$ 0.80} & \textbf{0.33 $\pm$ 0.13} & \textbf{1.07 $\pm$ 0.47} & \textbf{18.02 $\pm$ 6.00} \\
        \midrule
        \multirow{7}{*}{Potsdam} & Bicubic & 1.19 $\pm$ 0.52 & 0.78 $\pm$ 0.31 & 0.73 $\pm$ 0.26 & 2.11 $\pm$ 0.76 & 0.21 $\pm$ 0.16 & 7.17 $\pm$ 2.67 \\
         & RRDPM & 0.99 $\pm$ 0.54 & 0.66 $\pm$ 0.32 & 0.48 $\pm$ 0.35 & 1.79 $\pm$ 0.83 & 0.19 $\pm$ 0.17 & 4.06 $\pm$ 2.66 \\
         & GSRMTL & 0.96 $\pm$ 0.66 & 0.52 $\pm$ 0.36 & 0.34 $\pm$ 0.29 & 1.37 $\pm$ 0.90 & 0.18 $\pm$ 0.17 & \underline{3.84 $\pm$ 2.64} \\
         & JSPSR & 0.91 $\pm$ 0.55 & 0.54 $\pm$ 0.31 & 0.41 $\pm$ 0.27 & 1.45 $\pm$ 0.77 & 0.19 $\pm$ 0.17 & 4.77 $\pm$ 2.64 \\
         & Real-GDSR & \underline{0.72 $\pm$ 0.51} & \underline{0.39 $\pm$ 0.28} & \underline{0.27 $\pm$ 0.24} & \underline{1.06 $\pm$ 0.73} & \underline{0.17 $\pm$ 0.17} & 3.89 $\pm$ 2.70 \\
         & ResDepth & 0.78 $\pm$ 0.51 & 0.43 $\pm$ 0.28 & 0.30 $\pm$ 0.24 & 1.16 $\pm$ 0.74 & 0.17 $\pm$ 0.17 & 4.23 $\pm$ 2.49 \\
         & DA-GDAD (Ours) & \textbf{0.69 $\pm$ 0.48} & \textbf{0.38 $\pm$ 0.27} & \textbf{0.26 $\pm$ 0.23} & \textbf{1.02 $\pm$ 0.70} & \textbf{0.16 $\pm$ 0.17} & \textbf{3.35 $\pm$ 2.50} \\
        \midrule
        \multirow{7}{*}{Vaihingen} & Bicubic & 1.21 $\pm$ 0.40 & 0.83 $\pm$ 0.27 & 0.84 $\pm$ 0.27 & 0.28 $\pm$ 0.08 & 0.21 $\pm$ 0.08 & 8.02 $\pm$ 2.45 \\
         & RRDPM & 0.93 $\pm$ 0.45 & 0.60 $\pm$ 0.29 & 0.53 $\pm$ 0.29 & 0.20 $\pm$ 0.09 & 0.20 $\pm$ 0.11 & 4.75 $\pm$ 2.63 \\
         & GSRMTL & 0.75 $\pm$ 0.40 & 0.48 $\pm$ 0.23 & 0.41 $\pm$ 0.20 & 0.16 $\pm$ 0.07 & 0.15 $\pm$ 0.09 & 4.13 $\pm$ 2.23 \\
         & JSPSR & 0.79 $\pm$ 0.40 & 0.51 $\pm$ 0.24 & 0.45 $\pm$ 0.21 & 0.17 $\pm$ 0.07 & 0.17 $\pm$ 0.09 & 4.86 $\pm$ 2.34 \\
         & Real-GDSR & \underline{0.62 $\pm$ 0.32} & \underline{0.39 $\pm$ 0.18} & 0.39 $\pm$ 0.18 & \underline{0.13 $\pm$ 0.05} & \textbf{0.14 $\pm$ 0.05} & \underline{4.03 $\pm$ 1.94} \\
         & ResDepth & 0.68 $\pm$ 0.38 & 0.42 $\pm$ 0.22 & \underline{0.36 $\pm$ 0.18} & 0.14 $\pm$ 0.07 & 0.16 $\pm$ 0.09 & 4.67 $\pm$ 2.19 \\
         & DA-GDAD (Ours) & \textbf{0.61 $\pm$ 0.34} & \textbf{0.38 $\pm$ 0.19} & \textbf{0.33 $\pm$ 0.17} & \textbf{0.13 $\pm$ 0.06} & \underline{0.14 $\pm$ 0.09} & \textbf{3.67 $\pm$ 2.12} \\
        \bottomrule
    \end{tabular}
    }
\end{table*}

\section{Additional Visualization Analysis}

\subsection{Visualization of Geometric Degradation Descriptors}
\begin{figure}[t]
    \centering
    \includegraphics[width=\columnwidth]{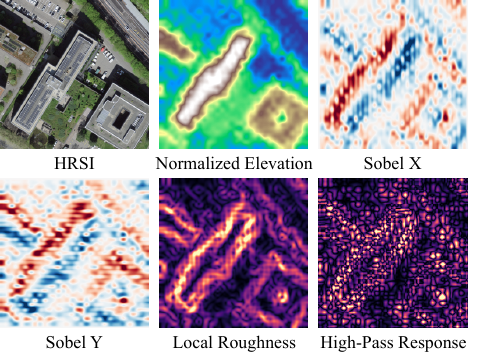}
    \caption{Visualization of the five geometric descriptors in GDD.}
    \label{fig:supp_gdd}
\end{figure}

Fig.~\ref{fig:supp_gdd} shows GDD descriptors from normalized, bicubically upsampled LRDSM: relative elevation, horizontal and vertical Sobel gradients, $5\times5$ local roughness, and absolute high-frequency deviations from the local mean. Together, they encode elevation transitions and local surface variation.

\subsection{Visualization of Multi-Scale Degradation Maps}
\label{sec:q_visualization}

\begin{figure}[t]
    \centering
    \includegraphics[width=\columnwidth]{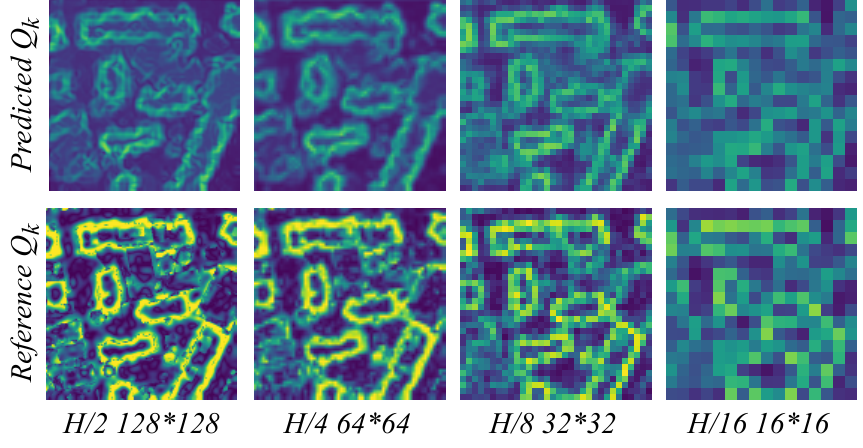}
    \caption{Visualization of multi-scale degradation maps predicted by MGDE and their corresponding reference targets. The first row shows the predicted degradation maps $Q_k$, while the second row presents the reference maps $Q_k^*$ derived from elevation reconstruction errors. From left to right, the four spatial scales are $\frac{H}{2}$, $\frac{H}{4}$, $\frac{H}{8}$, and $\frac{H}{16}$.}
    \label{fig:supp_qmaps}
\end{figure}

Fig.~\ref{fig:supp_qmaps} compares MGDE predictions with error-derived supervision at $\frac{H}{2}$, $\frac{H}{4}$, $\frac{H}{8}$, and $\frac{H}{16}$. The predicted degradation maps exhibit spatial patterns consistent with the supervision maps, with stronger responses concentrated around building boundaries and geometrically complex regions, where elevation discontinuities and fine structural details are more susceptible to degradation. At finer scales, MGDE captures localized geometric degradation and preserves detailed spatial variations, whereas coarser predictions exhibit smoother responses that characterize broader degradation patterns. Such scale-dependent representations provide complementary degradation information, allowing subsequent feature fusion to adaptively incorporate HRSI features according to the spatial distribution of geometric degradation at each scale. These observations suggest that MGDE learns meaningful multi-scale degradation representations rather than relying solely on local elevation variations.

\subsection{SAM 3-Based Building Segmentation Visualization}

\begin{figure}[t]
    \centering
    \includegraphics[width=\columnwidth]{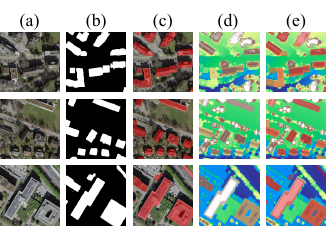}
    \caption{Visualization of SAM 3-based building segmentation on three representative samples from the SWISS dataset using the text prompt ``building''. (a) HRSI. (b) Binary building masks. (c) Building masks overlaid on HRSI. (d) Reference HRDSM. (e) Building masks overlaid on HRDSM.}
    \label{fig:supp_sam3}
\end{figure}

Fig.~\ref{fig:supp_sam3} shows SAM 3 building masks obtained with the prompt ``building'' and their alignment with HRSI and HRDSM. The masks locate candidate buildings; the reference DSM further selects height-discontinuity profiles for the boundary evaluation. These masks are not ground-truth building annotations.

\section{Additional Ablation Studies}
\label{sec:additional_ablations}

\noindent\textbf{Experimental Protocol.} All internal ablations use SWISS at $\times8$, identical data splits and degradation settings, and the training and checkpoint-selection protocol of Sec.~\ref{sec:supp_implementation}. Only the component under study is modified; MGDE and BDCSI remain active unless explicitly ablated.

\subsection{Ablation Study of MGDE Components}
\label{sec:mgde_ablation}
We compare the full MGDE with a four-stage strided-convolution MDE baseline that independently predicts sigmoid degradation maps via $1\times1$ convolutions, and with variants that incrementally incorporate GDD and MRFE. The full MGDE additionally includes CDA. Table~\ref{tab:supp_mgde_ablation} evaluates the incremental contribution of each component while keeping the reconstruction network unchanged.

\begin{table}[H]
    \caption{Ablation study of the internal components of MGDE on the SWISS dataset at $\times8$.}
    \label{tab:supp_mgde_ablation}
    \centering
    \setlength{\tabcolsep}{2pt}
    \renewcommand{\arraystretch}{1.1}
    \resizebox{\columnwidth}{!}{%
\begin{tabular}{@{}lccccc@{}}
        \toprule
        Configuration & GDD & MRFE & CDA & RMSE (m)$\downarrow$ & MAE (m)$\downarrow$ \\
        \midrule
        MDE Baseline & -- & -- & -- & 2.25 $\pm$ 0.78  & 1.38  $\pm$ 0.47 \\
        GDD Only & \checkmark & -- & -- & 2.25 $\pm$ 0.72  & 1.38  $\pm$ 0.47 \\
        GDD + MRFE & \checkmark & \checkmark & -- & 2.14 $\pm $ 0.74 & 1.27 $\pm$ 0.44   \\
        Full MGDE & \checkmark & \checkmark & \checkmark & 2.03 $\pm$ 0.79 & 1.19 $\pm$ 0.50 \\
        \bottomrule
    \end{tabular}}
\end{table}

As shown in Table~\ref{tab:supp_mgde_ablation}, adding GDD alone does not change the mean RMSE or MAE at the reported precision. This suggests that local geometric descriptors alone are insufficient to improve reconstruction without further feature processing. Incorporating MRFE reduces RMSE from 2.25 to 2.14 m, while adding CDA further reduces it to 2.03 m, indicating the benefit of learning and aggregating multi-scale geometric cues.

\subsection{Ablation Study of BDCSI}
\label{sec:bdcsi_ablation}

Table~\ref{tab:supp_bdcsi_ablation} compares top-down, bottom-up, and bidirectional BDCSI propagation, motivated by multi-resolution feature exchange~\cite{supp_hrnet}. All variants retain the same degradation-discrepancy gates and other modules.

\begin{table}[H]
    \caption{Ablation study of cross-scale propagation directions in BDCSI on the SWISS dataset at $\times8$.}
    \label{tab:supp_bdcsi_ablation}
    \centering
    \setlength{\tabcolsep}{2pt}
    \renewcommand{\arraystretch}{1.1}
    \begin{tabular}{@{}lcccc@{}}
        \toprule
        Configuration & \shortstack{Top-\\down} & \shortstack{Bottom-\\up} & RMSE (m)$\downarrow$ & MAE (m)$\downarrow$ \\
        \midrule
        Top-down Only & \checkmark & -- & 2.06 $\pm$ 0.72 & 1.20 $\pm$ 0.47   \\
        Bottom-up Only & -- & \checkmark & 2.05 $\pm$ 0.66 & 1.20 $\pm$ 0.44  \\
        Bidirectional & \checkmark & \checkmark & 2.03 $\pm$ 0.79 & 1.19 $\pm$ 0.50  \\
        \bottomrule
    \end{tabular}
\end{table}

The modest gain from bidirectional propagation may reflect the complementary roles of the two directions. Coarse-to-fine interaction provides structural context but can weaken localized elevation discontinuities, whereas fine-to-coarse interaction retains detailed geometric responses but may also carry local degradation artifacts. Combining them allows the degradation-discrepancy gates to balance contextual consistency against boundary detail. Since the same-scale features and gating mechanism are shared by all variants, the limited improvement is also consistent with substantial information already being available through the single-direction paths.

\end{document}